\PassOptionsToClass{12pt}{jmlr}
\PassOptionsToPackage{hyphens}{url}
\PassOptionsToPackage{dvipsnames}{xcolor}
\documentclass[pmlr]{jmlr}
\jmlrproceedings{}{}\jmlrvolume{}\jmlrpages{}\jmlryear{2026}
\jmlrworkshop{Preprint, December 30, 2026}
\usepackage[T1]{fontenc}
\usepackage{times}
\usepackage{microtype,mathtools,booktabs,float,array}
\usepackage{enumitem}
\numberwithin{theorem}{section}

\definecolor{paperlink}{HTML}{205978}
\hypersetup{colorlinks=true,citecolor=paperlink,linkcolor=paperlink,urlcolor=paperlink}
\title[Two Histograms Can Match a Full Adaptive Log]{Two Histograms Can Match a Full Adaptive Log}
\author{\Name{Jianghong Zhou} \Email{\normalfont\small\href{mailto:zhoujianghong232@gmail.com}{\textcolor{black}{zhoujianghong232@gmail.com}}}\\
 \Name{Hao Rong}\\
 \Name{Chen Lin}}
\hypersetup{pdfauthor={Jianghong Zhou, Hao Rong, Chen Lin},
 pdftitle={Two Histograms Can Match a Full Adaptive Log},pdfsubject={Learning theory},hypertexnames=false}
\newcommand{\F}{\mathcal F}\newcommand{\G}{\mathcal G}\newcommand{\E}{\mathbb E}\newcommand{\Prb}{\mathbb P}\newcommand{\R}{\mathbb R}\newcommand{\Q}{\mathbb Q}\newcommand{\one}{\mathbf 1}\newcommand{\TV}{\operatorname{TV}}\newcommand{\Ldim}{\operatorname{Ldim}}\newcommand{\VC}{\operatorname{VCdim}}\newcommand{\norm}[1]{\left\|#1\right\|}
\DeclareMathOperator{\Proj}{Proj}
\begin{document}
\maketitle
\begin{abstract}
For path queries on a tree, one time split can preserve all the accuracy of a fully ordered log. We observe the items chosen by an adaptive system. An analyst may inspect the log before choosing a category and asking how much probability the system assigned to it on average. We measure the expected largest error across categories and require uniform consistency on independent, identically distributed data. On paths under unrestricted adaptive sampling, the optimal limiting worst-case error is $1/2$ with separate early and late counts. Merging them doubles it to $1$. The early sample narrows the possible routes. Later counts reveal how often the remaining routes disagree. We characterize the price of consistency through the errors that can hide in a randomly ordered record. For one query class of VC dimension two, even full order leaves optimal error $3/4$.
\end{abstract}
\section{Introduction}
A recommender shows a sequence of products. An analyst notices a cluster and asks how much probability the system gave it on average. We can count impressions exactly. Recovering probabilities is harder because the same data suggested which group to count.

A logging system must decide what to keep before anyone chooses the group. For paths in a tree, a single boundary between early and late counts can be worth as much as the entire sequence. The reason is easiest to see on a map.
\paragraph{A route drawn after the walk.}
A walker flips a fair coin at every fork. Draw the route afterwards. Every recorded turn lies on the route, yet just before each turn the walker assigned probability $1/2$ to taking it. The unchosen roads left no trace.

Now fix the route in advance and draw road segments independently from it. Every observation still lies on the route, and this time the probability is one. An analyst who sees only counts can face identical evidence in both cases.
\paragraph{What the analyst needs to know.}
For each route, imagine replaying each step from the history just before it. How often would the next road be on that route? We average these probabilities over the recorded histories~\citep{dawid}. For a route fixed before sampling, its observed frequency is unbiased. A user free to inspect the log can instead pick the route with the largest error. We therefore seek one estimate that works for all routes at once.

\begin{figure}[htbp]
\centering
\includegraphics[width=.97\linewidth]{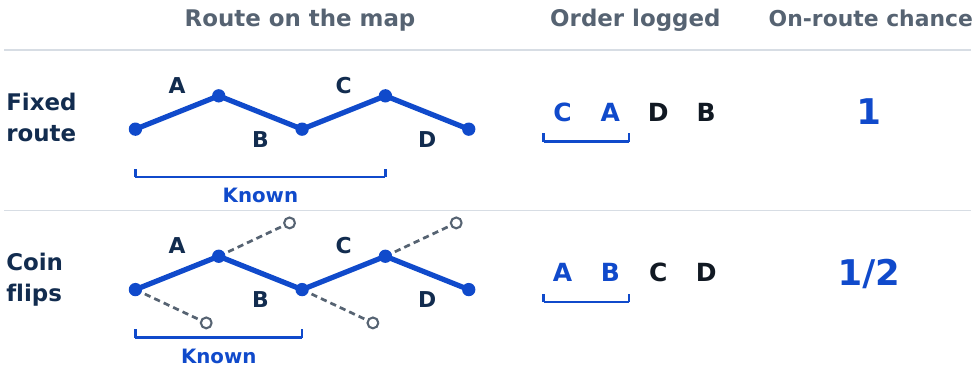}
\caption{Both logs contain each blue road once. The grey forks are choices absent from the log. The brackets show which roads must belong to any route containing the first two entries. The last column gives the probability of drawing a blue road at each recorded history.}
\label{fig:split-log}
\end{figure}

\paragraph{Why keep an early count?}
In a walk, a new road can appear only after the walker reaches it. In an independent sample even the last road can appear first. Figure~\ref{fig:split-log} shows one such difference. Section~\ref{sec:iid-frontier} matches the entire distribution of the counts in two experiments, including repeats.

Consider routes containing both early observations in Figure~\ref{fig:split-log}. In the top log all these routes contain B, so only D can separate them later. In the bottom log both C and D can. Our method runs this check for every group of routes with identical answers on a short initial part of the log. It counts how often later observations can still separate members of a group. If disagreements are rare in every group, we can trust the observed frequencies. Otherwise we report $1/2$, which is within $1/2$ of every probability. This check needs just two sets of counts. Its purpose is to decide when frequencies are safe to use, even if we cannot tell which process produced the log.

\paragraph{How much can order buy?}
At a fork with $k$ equally likely exits the gap in our example grows to $1-1/k$. With no cap on $k$, a rule accurate on all i.i.d.\ samples can be wrong by almost one if it sees only counts. For paths the split brings this down to $1/2$, the best possible even with full order (Theorem~\ref{thm:iid-order}). Why does a single split buy so much here? Once we know a road, we also know all its ancestors. A category without that structure can hide its dependence on past observations even when every timestamp is available.

\begin{figure}[!htbp]
\centering
\includegraphics[width=.88\linewidth]{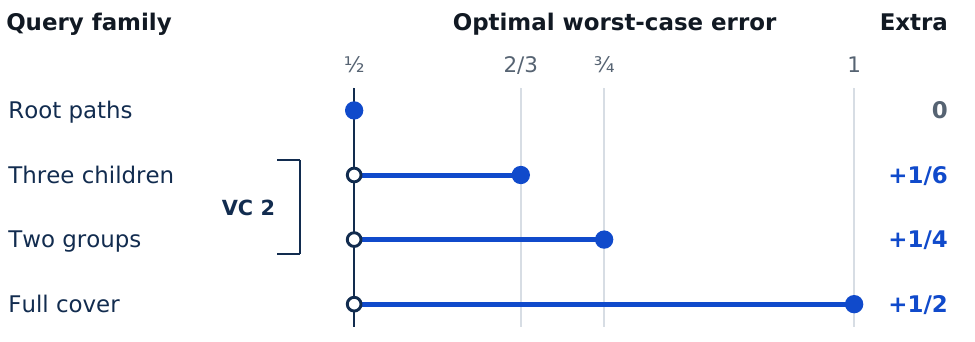}
\caption{The price of also being accurate on independent data. With full order and unrestricted choices, all four families have optimal limiting error $1/2$ before we impose this requirement. The blue dots show the new optima. The two middle families have the same VC dimension but different costs.}
\label{fig:stakes}
\end{figure}

Figure~\ref{fig:stakes} keeps the entire log and changes only the questions we ask of it. In the bottom row, insisting on accuracy for independent samples doubles the best worst-case error. A simple order check cannot prevent this. Several adaptive policies can produce a mixture in which every ordering of the same observations is equally likely.

We ask how far the probabilities assigned by the individual policies can still be from the frequencies in that mixture. Theorem~\ref{thm:criterion} turns this discrepancy into a rule for choosing an estimate. Proposition~\ref{prop:vc1-adapt} shows that order suffices for every binary class of VC dimension one.

\paragraph{When even order fails.}
We construct a VC-two class where a mixture already looks randomly ordered. Splitting siblings into two ordered groups raises the hidden discrepancy from $2/3$ for a ternary example to $3/4$ (Theorem~\ref{thm:split}). We prove the exact value at every support cap. The construction needs a growing supply of distinct items. On any fixed finite domain, including the class of all subsets of three points, empirical estimates are uniformly accurate even under adaptive sampling by Theorem~\ref{ext:thm:certificate}.

The split matters because we also want to learn from independent data. If we drop that requirement, the constant $1/2$ already attains the unrestricted minimax value on paths. Appendix~\ref{sec:chronology} gives a separate class with a $\Theta(1/k)$ gap at finite support caps $k\ge3$.

\FloatBarrier
\subsection{From sequential prediction to recovery from logs}
\paragraph{What was predictable at the time?}
The prequential view evaluates forecasts against what happens next \citep{dawid}. For a fixed category, subtracting its conditional probability from its indicator gives a martingale difference. Choosing the category afterwards brings us to uniform martingale laws \citep{rst}. They ask when empirical frequencies track conditional averages simultaneously. We ask what \emph{any} estimator can recover when these frequencies fail, and which parts of the sequence it needs. This also distinguishes recovery from predicting the next label in supervised online learning \citep{raman}.

\paragraph{What does a recommendation log retain?}
The Open Bandit Dataset records action probabilities alongside product displays \citep{saito21}. Such probabilities support inference in adaptive experiments \citep{hadad21,zhang21}. Consider an export retaining only the sequence of displayed products. Our target is the original system's average probability of displaying an item in a chosen group, conditional at each step on the preceding displays. This measures exposure under the observed system. Evaluating the reward of a different policy would require a different target.

A concrete query family comes from a frozen neural representation $z$ of each item. An analyst may fit a linear classifier after inspecting the log and ask for exposure to its positive class. Fix $z$ before sampling and let $v$ be the VC dimension of the classifiers. Theorem~\ref{ext:thm:orderadapt} covers all choices simultaneously. One estimator attains the limiting adaptive minimax risk and expected error $O(\sqrt{(v+1)/T})$ on $T$ independent draws from a common law, even for a classifier chosen afterwards.

\paragraph{Which departures from independent sampling matter?}
Adaptive data analysis studies questions chosen after seeing data \citep{dfhprr}. Here the sampling law itself can also change with the history, as in adversarial sampling \citep{abdmny}. We share the aim of combining benign and worst-case guarantees with work on bandits and smoothed online learning \citep{bubeckslivkins,smooth1,smooth2}. The key obstacle is that a mixture of adaptive policies can look perfectly exchangeable. Even a test for random order \citep{vng03,ramdas22} then sees no discrepancy. The quantity that matters for recovery is how far the individual policies' probabilities can lie from the common frequencies. We study this at a fixed horizon. Confidence sequences address coverage across time \citep{howard21}.
\section{What the analyst observes and estimates}\label{sec:definitions}
There are three different objects in the problem. A record lists the items that appeared. A query $f$ scores each item, for example by membership in a category. A policy specifies the distribution of the next item given the past. Only the first two objects are visible to the analyst.

Let $X$ be a nonempty countable domain and $\varnothing\ne\F\subseteq[0,1]^X$. For $P\in\mathcal L_{T,k}$, the law of $X_{1:T}$ has conditional kernels $\mu_t=P(X_t\in\cdot\mid X_{<t})$ with support size at most $k\in\mathbb N\cup\{\infty\}$ ($k=\infty$ is unrestricted). For record $x$, put
\[
 e_x(f)=T^{-1}\sum_t f(x_t),\qquad m_P(f;x)=T^{-1}\sum_t\mu_t(f).
\]
The first average counts what appeared. The second averages what the policy would have shown over repeated draws \emph{at each observed history}. The two averages are different even on the same record.

A report $M_T$ has uniform loss $\|M_T-m_P\|_\infty=\sup_{f\in\F}|M_T(f)-m_P(f;x)|$ and ordered minimax risk $\mathcal E_{T,k}=\inf_{M_T}\sup_{P\in\mathcal L_{T,k}}\E_P\|M_T-m_P\|_\infty$; $\mathcal R_{T,k}(\delta)$ replaces expectation by the $\delta$-quantile radius. Private randomness is permitted with measurable evaluations and losses; clipping to $[0,1]$ and seed averaging reduce expected minimaxima on countable $X$ to deterministic reports, and block averaging gives $e_k=\lim_T\mathcal E_{T,k}$ (Appendix~\ref{app:tilted}).

An ordered report sees $(X_{1:T},f)$; an order-blind (histogram) report sees $(\sum_t\delta_{X_t},f)$, with minimax risk $\mathcal E^{\mathrm{perm}}_{T,k}$ and $e_k^{\mathrm{perm}}=\limsup_T\mathcal E^{\mathrm{perm}}_{T,k}$. A common affine report uses $a+be_X(f)$. Write $U_{T,k}=\sup_P\E_P\sup_f|\sum_t(f(X_t)-\mu_t(f))|$, $B_k=\lim_T U_{T,k}/T$, and $B=B_\infty$ (Appendix~\ref{app:background}).

\paragraph{Visible-experiment coupling.} If two mixtures induce visible input--query laws within TV distance $\varepsilon$, maximal coupling of visible inputs and private seed bounds the sum of a clipped report's expected losses below by the difference in mean targets minus $\varepsilon$: two adaptive mixtures bound minimax risk by half that gap, while an adaptive and an i.i.d.\ mixture bound the sum of adaptive and i.i.d.\ risks.

\section{What random order can hide}\label{sec:criterion}
Write $R_{T,k}(M)=\sup_{P\in\mathcal L_{T,k}}\E_P\|M_T-m_P\|_\infty$ and $I_T(M)=\sup_p\E_{p^{\otimes T}}\|M_T-p\|_\infty$ for its i.i.d.\ risk. Here $p$ ranges over \emph{all} probability laws on $X$, even at finite adaptive cap $k$. Write $R_k(M),I(M)$ for the respective upper limits. We call $R_k(M)=e_k$ with $I(M)=0$ adaptation.

\paragraph{What can a random order hide?}
Consider two policies on two letters. One always writes $01$ and the other always writes $10$. If we choose between them by a fair coin, the two orders have equal probabilities. An observer of the pooled record sees random order even though each policy is deterministic. The error in this example is zero. To force an error the individual policies must also separate their assigned probabilities from the empirical frequencies. We optimize exactly that separation.

Fix a finite alphabet $A\subseteq X$ and block length $q$. Each policy $P$ on $A$ has conditional support at most $k$ and earns
\[
 d_P=\E_P\Delta(P,X),\qquad
 \Delta(P,x)=\|e_x-m_P(\cdot;x)\|_\infty .
\]
Pool finitely many policies with weights $u_P$. Require the pooled probabilities of words with the same histogram to agree. Only the pool must be exchangeable. Compute the target \emph{before} mixing, since the deployed policy knows which component was chosen.

For an integer $H\ge1$ restrict each transition probability to multiples of $1/H$. Write $\mathcal G_H$ for these finitely many policies, $O$ for an orbit of distinct reorderings and $\langle S\rangle_O$ for its uniform average. The following two finite programs have the same value $v_H=v_H(A,q,k)$:
\begin{align*}
 &\max_{u\in\Delta(\mathcal G_H)}\ \sum_P u_P d_P
 &&\text{subject to exchangeability},\\
 &\min_{S\ge0}\ \max_O\langle S\rangle_O
 &&\text{subject to }\E_P S\ge d_P\quad(P\in\mathcal G_H).
\end{align*}
Read the first program as a search for a hard example. It tries to hide large errors while making the order look random. The second program assigns a warning score $S$ to each possible record. The score must cover the expected error under every policy, yet stay small on average when the same items are randomly shuffled. Deterministic policies fill unused orbit mass in the dual (Appendix~\ref{app:exchange}).

\begin{theorem}[Finite games and the exact frontier]\label{thm:criterion}
For a binary class of finite VC dimension on countable $X$, define
\[
 \Xi_{q,k}=\sup_{A,H} v_H(A,q,k),\qquad
 \Xi_k=\inf_{q\ge1}\Xi_{q,k}.
\]
Then for every cap and $a\ge0$,
\[
 \inf_{M:I(M)\le a} R_k(M)=\max\{e_k,\Xi_k-a\}.
\]
Adaptation holds exactly when $\Xi_k\le e_k$. In this case $I_T=O(\sqrt{(1+\VC(\F))/T})$ is attainable. On fixed $A,q$ the value $V(A,q,k)$ allowing real transition probabilities satisfies
\[
 0\le V(A,q,k)-v_H(A,q,k)\le\frac{\min\{k,|A|\}}{4H^2}.
\]
\end{theorem}

The formula has two terms. No estimator can beat the unrestricted benchmark $e_k$. The second term says that each unit of error hidden in random order must be paid for on adaptive data or on independent data. Allowing error $a$ on independent data offsets at most $a$ of that cost.

\paragraph{When to use the empirical estimate.}
For $T\ge2$ use $q=\lfloor\sqrt T\rfloor$ and a bounded score $S_q$ from Lemma~\ref{lem:orbit}. Split the log into $m=\lfloor T/q\rfloor$ full blocks. Average their scores and near-minimax reports to obtain $\bar S,\bar B$. For $a=0$ output
\[
 \begin{cases}
 e_X,&\bar S\le\Xi_{q,k}+\sqrt{2\log(2T^2)/m},\\
 \bar B,&\text{otherwise}.
 \end{cases}
\]
For $a>0$ replace $e_X$ in the first line by the projection of $\bar B$ within $a$ of $e_X$. On a fixed finite alphabet one may instead add the grid error to the dual score and then clip at one, with threshold budget $v_H+\min(k,|A|)/(4H^2)$. This decision is valid for policies and product laws on that alphabet. No single finite restriction certifies the infinite-domain limit.

\paragraph{Why the two risks add up.}
The comparison of sampling with and without replacement~\citep{df80} approximates short exchangeable blocks by product mixtures up to the probability of sampling a position twice. Coupling on the common record charges the hidden deviation to the two risks and the empirical i.i.d.\ error. In the other direction block concentration makes the score an upper bound on deviation with high probability, up to vanishing slack. Conditional on the list of block histograms under a uniform shuffle, the internal orders are independent and uniform. Thus even for \emph{each fixed histogram}, a random ordering triggers the fallback with probability at most $T^{-2}$. Appendix~\ref{app:exchange} gives both proofs and the finite-block remainder.

\subsection{Recovery benchmarks}\label{sec:bench} For finite $k\ge2$ put $b_k=2(1-1/\sqrt k)/(k-1)$, $c_k=(k-1)/(2k)$, and
\[
 \ell_k=\frac{k-1}{2k}+\frac{(1-1/\sqrt k)^2}{k(k-1)}.
\]
An identity-menu tree of arity $m$ and depth $H$ assigns $m$ distinct points to each internal node of a full $m$-ary tree so every leaf query realizes the identity row at every ancestor. Arity $m$ is persistent if such trees exist for all $H\ge1$. The directional isolation widths $w_+,w_-$ are the suprema of $\{1\}$ and persistent arities in $\F$ and $1-\F$; infinite width in either direction forces $B=1$. Appendix~\ref{app:reference} proves that $e_k=e_k^{\mathrm{perm}}=\ell_k$ on root paths, $e_k\ge\ell_k$ under infinite directional width, and $e_k^{\mathrm{perm}}\le u_k$ universally on binary classes ($u_2=1-1/\sqrt2$, $u_3=2/3-1/(2\sqrt3)$, $u_k=1/2-1/[4(k-1)]$ for $k\ge4$). At slope $b=b_k$, root paths have asymmetric positive/negative local envelopes $g_+=b-1/k$ and $g_-=c_kb^2$ with $2\ell_k=1-b+g_++g_-$.

\section{How a prefix protects empirical estimates}\label{sec:discussion}
Minimax affine reports shrink empirical frequencies, incurring constant bias on i.i.d.\ data. We first build a design-free histogram certificate for tight laws (and partial propensity bounds in Appendix~\ref{app:partition-sec}), then use a chronological prefix for uniform i.i.d.\ adaptation without tightness.

\subsection{A certificate that needs no design information}
\begin{theorem}[Observable deviation certificate]\label{ext:thm:certificate}
For any fixed finite $A\subset X$, $0<\eta<1$, and $\widehat P_T=T^{-1}\sum_t\delta_{X_t}$, put
\[
 D_{T,A}(\eta)=\min\Big\{1,\widehat P_T(A^c)+
 \sqrt{\frac{|A|\log 2+\log(1/\eta)}{2T}}\Big\}.
\]
Under every adaptive law, without support or dimension assumptions, $\Prb_P(\norm{e_X-m_P}_\infty>D_{T,A}(\eta))\le\eta$ over $[0,1]^X$.
\end{theorem}
\begin{proof}
With $\bar P_T=T^{-1}\sum_t\mu_t$, conditional Hoeffding over $S\subseteq A$ bounds $\widehat P_T(S)-\bar P_T(S)$ by the radical outside probability $\eta$; arbitrary sets add $\le\widehat P_T(A^c)$, bounding TV.
\end{proof}
For $x,z,m\in[0,1]$, $D\ge0$, and $I=[x-D,x+D]\cap[0,1]$,
\begin{equation}\label{eq:projection}
 |\Proj_I z-m|\le\max\{|z-m|,(|x-m|-D)_+\},
\end{equation}
and $|\Proj_I z-x|\le D$. Laws are empirically tight in mean if $\inf_{A\text{ finite}}\limsup_T\E\widehat P_T(A^c)=0$ (uniformly with $\sup_P$ inside).
\begin{theorem}[Minimaxity with benign-law consistency]\label{ext:thm:adapt}
Take finite $A_T\uparrow X$ with $|A_T|=o(T)$, $\eta_T\downarrow0$ with $\log(1/\eta_T)=o(T)$, and $D_T=D_{T,A_T}(\eta_T)$. For a clipped base $M_T$ with measurable projected loss, $\widetilde M_T(f)=\Proj_{[e_X(f)-D_T,e_X(f)+D_T]\cap[0,1]}M_T(f)$ increases expected loss and tail probabilities of $M_T$ by at most $\eta_T$ (preserving asymptotic minimaxity over $\mathcal L_{T,k}$) while achieving vanishing expected loss on every empirically tight process---uniformly over uniformly tight families, including any fixed i.i.d.\ law on countable $X$ and any adaptive family dominated by a fixed $\nu$ at smoothing level $\sigma>0$.
\end{theorem}
\begin{proof}
By \eqref{eq:projection}, projection never increases loss on certificate success and costs $\le1$ on failure ($\le\eta_T$); tightness implies $\E D_T\to0$ and expected loss $\le2\E D_T+\eta_T$.
\end{proof}

\subsection{Uniform i.i.d. adaptation without tightness}
To adapt uniformly across all i.i.d.\ laws on arbitrary supports, a training prefix fixes brackets before validation on two geometric families of dimension $d$: (1)~\emph{ordered-coordinate classes}, applying one of $J$ fixed Boolean functions to $d$ initial-segment indicators $\one\{z_i(x)\in I_i\}$ along fixed ordered maps $z_i:X\to S_i$ (covering thresholds, intervals, rectangles, and root paths); and (2)~\emph{linear thresholds} $f_\theta(x)=\one\{\theta^\top z(x)\ge0\}$ for $z:X\to\R^d$ (affine halfspaces in dimension $d-1$ use a constant feature).
\begin{theorem}[Ordered adaptation at the i.i.d. rate]\label{ext:thm:orderadapt}
Fix either family on a countable domain, with VC dimension $v$. For every cap $k$ there are ordered reports $M_T$ with asymptotic adaptive risk $e_k$, optimal uniform i.i.d.\ rate $\sup_p\E_{p^{\otimes T}}\|M_T-p\|_\infty\le\min\{1,C_0\sqrt{(v+1)/T}\}$, and ($T\ge2$)
\[
 \sup_{P\in\mathcal L_{T,k}}\E_P\|M_T-m_P\|_\infty
 \le\mathcal E_{T,k}+3\sqrt{\Lambda_T/T},
\]
where $\Lambda_T=O(d\log(dT)+\log J)$ for ordered cuts and $\Lambda_T=O(d^2\log(dT))$ for linear thresholds in $\R^d$.
\end{theorem}

\paragraph{When to use the base report.}
A base report is an estimate we can rely on under arbitrary sampling. A number computed from the record bounds the possible error of the empirical frequencies. If that number is small we can use the frequencies directly. Otherwise we return the base report.

 For $T\ge2$ set $\eta=T^{-2}$ and take a clipped base $B_T$ within $\eta$ of $\mathcal E_{T,k}$. Existence follows from the infimum. For asymptotic optimality one can instead use block averages (Appendix~\ref{app:tilted}) or explicit benchmark bases: $(\ell_k-g_+)+b_k e_X$ on root paths ($1/2$ at $k=\infty$), $1/4+e_X/2$ on full thresholds on an infinite countable linear order at $k=\infty$, and $1/2$ on full affine halfspaces on $\Q^d$ or $\R^d$ ($d\ge2$, $k=\infty$; Appendices~\ref{app:reference}, \ref{ext:sec:adapt}). Given $D_{T,n}$ with $\Prb_P(\|e_X-m_P\|_\infty>D_{T,n})\le\eta$ for all $P\in\mathcal L_{T,k}$ and $\Prb_{p^{\otimes T}}(D_{T,n}>a_T)\le\eta$ for all $p$, output $e_X$ when $D_{T,n}\le a_T$ and $B_T$ otherwise: adaptive risk is $\le\mathcal E_{T,k}+a_T+2\eta$, and i.i.d.\ excess over $e_X$ is $\le\eta$ (Appendix~\ref{app:empirical-rate}).

\begin{figure}[htbp]
\centering
\includegraphics[width=.95\linewidth]{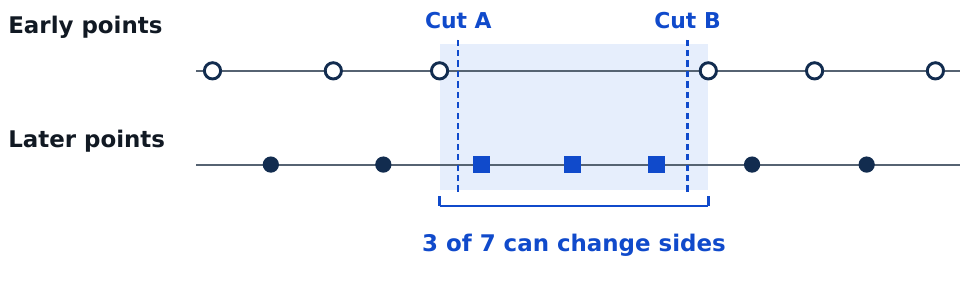}
\caption{Only points in the shaded gap can distinguish the two cuts. Both agree on every early observation, yet three of the seven later observations switch sides. The same calculation checks a group of paths that look identical on the early roads.}
\label{fig:linear-brackets}
\end{figure}

\paragraph{Which later observations can change an answer?}
Imagine a query asking whether a number falls below a cutoff. Two cutoffs in the same gap between consecutive early points give identical answers on the early sample. The late points tell us what that agreement is worth. In Figure~\ref{fig:linear-brackets}, moving the cutoff from A to B changes exactly three answers. No choice within the gap can change more. We measure this uncertainty in every gap and use the largest value.

For general queries we replace the two cuts with a lower and an upper prediction. Together they form a \emph{bracket}. Its width is their difference. We fix them before checking the later data.

Train on $X_{1:n}$ and validate on $N=T-n$ draws. Cover $\F$ by brackets $l\le f\le u$ with at most $H_n$ endpoints fixed by $X_{1:n}$. For each bracket let $u-l\le w$ for a width bound $w$ vanishing on $X_{1:n}$. Write $\mathcal W_n$ for these bounds, all drawn from a fixed class $\mathcal W$. Set
\[
 Q=\max_{w\in\mathcal W_n}e_{\mathrm{val}}(w),\qquad
 \varepsilon_n=\sqrt{\frac{\log(2H_n/\eta)}{2N}}.
\]
We cannot use the first $n$ observations to validate brackets they helped choose. We allow the full $n/T$ error for that part. On the remaining draws the empirical frequency of a query differs from either endpoint by at most $Q$. Conditional Hoeffding controls the deviation of every endpoint from its assigned average by $\varepsilon_n$, with failure probability at most $\eta$. Sandwiching the query between its endpoints gives
\[
 D_{T,n}=\min\{1,n/T+(N/T)(Q+\varepsilon_n)\}.
\]

Under $p^{\otimes T}$ the early sample is a uniform $n$-subset conditional on the pooled observations. It misses a trace of size $r$ with probability $\binom{T-r}{n}/\binom Tn\le e^{-nr/T}$. Consequently $\Prb_{p^{\otimes T}}(NQ\ge r)\le\Pi_{\mathcal W}(T)e^{-nr/T}$. Take
\begin{align*}
 \Lambda_T&=\max\{\log(2H_T/\eta),\log(\Pi_{\mathcal W}(T)/\eta)\},&
 r_T&=\lceil(T/n)\log(\Pi_{\mathcal W}(T)/\eta)\rceil,\\
 n&=\min\{\lfloor T/2\rfloor,\lceil\sqrt{T\Lambda_T}\rceil\},&
 a_T&=\min\{1,(n+r_T+N\varepsilon_n)/T\}.
\end{align*}
Then $\min\{1,a_T+2\eta\}\le3\sqrt{\Lambda_T/T}$. A longer prefix shrinks the gaps but leaves fewer observations to check them.

\paragraph{Ordered cuts and linear thresholds.} Sorting $X_{1:n}$ in each coordinate forms at most $2n+1$ singleton cells and open gaps, yielding $H_n\le2J(2n+2)^{2d}$ and $\Pi_{\mathcal W}(T)\le(T+1)^{2d}$.

For linear thresholds in $[-1,1]^d$, the $n$ training hyperplanes $v^\top z(X_i)=0$ and $2d$ cube facets form polyhedral sign cells; by Carath\'eodory's theorem, each cell point is a positive convex combination of $\le d+1$ cell vertices ($\le(n+2d)^d$ vertices). Any $(d+1)$-vertex tuple without mixed strict training signs defines $m(x)=\min_j v_j^\top z(x)$, $q(x)=\max_j v_j^\top z(x)$, valid brackets $l(x)=\one\{m(x)\ge0\}$, $u(x)=\one\{q(x)>0\text{ or }m(x)=q(x)=0\}$ even on faces, and zero-training width $\one\{m(x)<0<q(x)\}$, giving $H_n\le2(n+2d)^{d(d+1)}$ and $\Pi_{\mathcal W}(T)\le(T+1)^{2(d+1)^2}$. Using the canonical bottom-vertex triangulation of the hyperplane arrangement~\citep{matousek02} cuts active simplices to $O_d((n+2d)^d)$ and fixed-$d$ validation time from $T^{\Theta(d^2)}$ to $O_d(T^{1+d/2}(\log T)^{d/2})$ (Appendix~\ref{app:partition-sec}).

\section{What a histogram loses}\label{sec:iid-frontier}
\subsection{How many different items can appear?}
Return to the walker. The first visit to a junction is the opportunity to hide a choice. Replaying a road already chosen contributes no new discrepancy in the construction below. Thus the number of \emph{distinct} observations, rather than just the length of the log, determines how far apart the two explanations can be.

On the tree of all finite words over a countably infinite alphabet, let $\mathcal P$ consist of indicators of edges on each infinite branch. On these root paths ($\VC(\mathcal P)=1$), a minimax report is order-blind, yet uniform i.i.d.\ consistency separates ordered and histogram reports at scale $1/2$ versus $1$. Write $R_{T,k}^{\mathrm{perm}}$ for the adaptive risk of a histogram report, $\gamma_k=1-1/k$ ($1/\infty=0$) and $\ell_\infty=1/2$.
\begin{theorem}[The cost of forgetting order for adaptation]\label{thm:iid-order}
For every $T\ge1$ and $2\le k\le\infty$, any order-blind report on $\mathcal P$ satisfies $R_{T,k}^{\mathrm{perm}}(M)+I_T(M)\ge\gamma_k$, with exact frontier $\inf_{M\text{ order-blind}:\,I(M)\le a}R_k(M)=\max\{\ell_k,\gamma_k-a\}$ ($a\ge0$), whereas ordered reports attain $R_k(M)=\ell_k$ and $I(M)=0$.
\end{theorem}
Let $I_{T,s}$ restrict i.i.d.\ laws to support size at most $s$.
\begin{proposition}[Support growth]\label{prop:support-growth}
On root paths, for any histogram report, $T,s\ge1$ and $2\le k\le\infty$, $R_{T,k}^{\mathrm{perm}}(M)+I_{T,s}(M)\ge\gamma_k(s/T)[1-(1-1/s)^T]$. For $s_T=o(T)$, projecting any asymptotically minimax histogram base preserves its limiting adaptive risk on countable $X$ with i.i.d.\ risk $O(\sqrt{(s_T+\log T)/T})$.
\end{proposition}
\begin{proof}
\emph{Two sampling rules, one histogram.}
First draw a path $\beta$ by choosing its first $s$ letters independently and uniformly from $[k]$, then fix its suffix. Given this path, sample $T$ independent depths uniformly from $[s]$. Every resulting edge is on $\beta$, so the assigned probability of this category is one at every step. Write $C_j$ for the number of visits to depth $j$ and $K$ for the number of distinct depths visited.

Now draw the counts first. Process the depths in increasing order. For a depth never visited, choose its letter in advance. At a visited depth draw one of the $k$ children uniformly, then repeat the chosen edge for the remaining $C_j-1$ visits. The joint law of the path and the histogram is unchanged. But the policy assigns the eventual path probability $1/k$ on the first visit at each depth and one on each repeat. The difference between the mean targets is
\[
 \gamma_k\E[K]/T=\gamma_k(s/T)\big[1-(1-1/s)^T\big].
\]
The observer must give the same answer under this coupling. Hence the two risks sum to at least the displayed difference. At fixed $T$, let $s$ tend to infinity for Theorem~\ref{thm:iid-order}, and then let $k$ grow for unrestricted support.

\emph{Matching the bound.}
The affine base in Appendix~\ref{app:reference} can be projected onto $[e_X-a,e_X+a]\cap[0,1]$. For a scalar target $m$ the projected error is at most the larger of the base error and $(|e_X-m|-a)_+$. Both terms are controlled on the same high-probability event. For the base use the block bound of Appendix~\ref{app:background} with the two signed envelopes in Appendix~\ref{app:reference}. For the empirical deviation, every binary query satisfies
\[
 |e_X(f)-m_P(f;X)|\le T^{-1}\sum_t(1-\mu_t(X_t)).
\]
The conditional mean of each summand is $1-\sum_x\mu_t(x)^2\le\gamma_k$. Conditional Hoeffding and a union bound now give projected error at most $\max\{\ell_k,\gamma_k-a\}+o_P(1)$ uniformly over policies. Boundedness gives the same limiting expected upper bound. Under i.i.d.\ sampling the empirical error vanishes uniformly by the VC bound. With order, the prefix rule of Theorem~\ref{ext:thm:orderadapt} achieves both goals.

For small support, the proof in Appendix~\ref{app:discovery} codes discoveries in order of appearance. The resulting radius needs only their count $K_T$, available from the histogram.
\[
 D_T^{\mathrm{disc}}=\min\left\{1,\frac{K_T}{T}+
 \sqrt{\frac{K_T\log2+\log(T/\eta)}{2T}}\right\}
\]
At $\eta=T^{-2}$, this gives the stated rate for $s_T=o(T)$.
\end{proof}
\begin{corollary}[Proportional support]\label{cor:prop-support}
On $\mathcal P$ with $s_T/T\to c>0$, $h(c)=c(1-e^{-1/c})$, and $\psi(x)=x+\sqrt{x(\log 2)/2}$, optimal limiting histogram risk under $I_{T,s_T}\to0$ lies in $[\max\{\ell_k,\gamma_k h(c)\},\max\{\ell_k,\min(1,\psi(h(c)))\}]$, with $O(T^{-1/2})$ i.i.d.\ risk for the upper rule (Appendix~\ref{app:discovery}).
\end{corollary}
\begin{figure}[htbp]
\centering
\includegraphics[width=.92\linewidth]{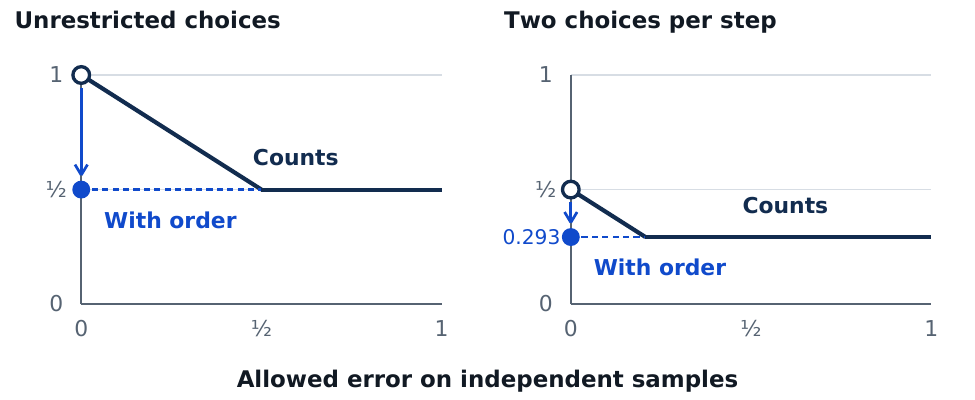}
\caption{How much accuracy must a counts-only rule give up on independent data? The vertical axis is the smallest limiting worst-case error on paths. At left, a counts-only rule reaches $1/2$ only by allowing i.i.d.\ error of at least $1/2$. The blue arrow shows what one split saves. At right the lower plateau is $1-1/\sqrt 2$.}
\label{fig:iid-frontier}
\end{figure}
\paragraph{Reading the tradeoff.}
Start at the open circle in Figure~\ref{fig:iid-frontier}. A counts-only rule can reduce its worst-case error by one unit for each unit of i.i.d.\ error it accepts, until it reaches the flat part. The split moves directly down to that level. At $k=\infty$ the same endpoints, $1$ and $1/2$, hold for full affine halfspaces on $\Q^d$ or $\R^d$ with $d\ge2$ (Appendix~\ref{app:identity-adapt}).

The loss of order matters even when the number of possible outcomes grows only as fast as the log. For $k_T=s_T=T$ a uniform sample visits about $(1-e^{-1})T$ distinct depths. Proposition~\ref{prop:support-growth} then forces limiting histogram risk at least $1-e^{-1}$ under consistency. In contrast, if $s_T=o(T)$ the fraction of discoveries vanishes and counts suffice.

\section{The VC boundary for ordered adaptation}\label{sec:vc-boundary}
The previous example shows that one split can be enough. Does this work for every class with few possible labelings? At VC dimension one it does. At dimension two, even the entire order can leave us unsure whether we should trust the frequencies. This is a statement about what dimension alone guarantees. Many particular classes of higher dimension, including intervals, still admit adaptation.

\begin{proposition}[Universal ordered adaptation at $\VC\le1$]\label{prop:vc1-adapt}
Every binary class $\F$ on a countable domain with $\VC(\F)\le1$ admits ordered reports with asymptotic adaptive risk $e_k(\F)$, finite-sample adaptive risk $\le\mathcal E_{T,k}(\F)+O(\sqrt{(\log T)/T})$, and uniform i.i.d.\ risk $\le\min\{1,C_0\sqrt{2/T}\}$.
\end{proposition}

\begin{theorem}[Limits of ordered reports]\label{thm:vc-boundary}
There exist a fixed countable-domain binary class $\F_{\mathrm{perm}}$ with $\VC(\F_{\mathrm{perm}})=3$, $\Ldim(\F_{\mathrm{perm}})=\infty$, and a fixed subclass $\F_2\subset\F_{\mathrm{perm}}$ with $\VC(\F_2)=2$, $\Ldim(\F_2)=\infty$, such that for all $T\ge1$, $2\le k\le\infty$, and ordered $M_T$,
\begin{align*}
 R_{T,k}(M)+I_T(M)&\ge\gamma_k\quad\text{on }\F_{\mathrm{perm}},\\
 R_{T,k}(M)+I_T(M)&\ge\min\{\gamma_k,2/3\}>e_k(\F_2)\quad\text{on }\F_2.
\end{align*}
For every $a\ge0$, the exact ordered frontiers are $\max\{e_k(\F_{\mathrm{perm}}),\gamma_k-a\}$ on $\F_{\mathrm{perm}}$ and $\max\{e_k(\F_2),\min(\gamma_k,2/3)-a\}$ on $\F_2$; in particular, $I(M)=0$ forces $R_\infty(M)\ge1$ on $\F_{\mathrm{perm}}$ and $R_\infty(M)\ge2/3$ on $\F_2$ (versus $e_\infty=1/2$).
\end{theorem}

\paragraph{Two geometries.}
At VC dimension one the sets of queries disagreeing with a fixed reference at each point are laminar. Ordering queries to make those sets intervals gives a prefix certificate (Appendix~\ref{app:vc-boundary}).

\paragraph{Hiding a walk in an apparently random order.}
In Figure~\ref{fig:split-log} the order helped because road names revealed where each road lay on the map. Now give the roads distinct random names. Along any fixed branch we see a uniform sample of names without replacement. With many more names than draws, this looks like independent sampling, since an independent sample is unlikely to repeat a name.

Choose a query after the walk. At every fork it marks the roads \emph{not} taken. The walk hits no mark, but with $k$ equally likely choices the chance of hitting a mark at each step was $1-1/k$. In the three-child class this gives $\min\{\gamma_k,2/3\}$ by using at most three exits. To force an error, the same query must also be rare in the independent population.

Here the tree matters again. A second branch can take a marked road only where it first diverges from the walk. After that it cannot return. A finite cover built using $S_3$ preserves this exclusion across copies. Two incomparable edges of one tree cannot occur together in another copy (Lemma~\ref{lem:vc-pair}). Hence a matched population of $m$ items contains at most one mark. The upper bound on $\F_2$ uses the same exclusion to identify a copy or reduce the observations to a nearly ordered chain (Appendix~\ref{app:copy-chain}).

\subsection{How two groups raise the error to three quarters}
At a three-way fork we can mark two roads out of three. Why not simply add more exits? With four children, marking all unchosen roads gives all three two-positive patterns on a triple and the all-positive pattern. Together with the empty and singleton patterns this would shatter the triple.

\begin{figure}[htbp]
\centering
\includegraphics[width=.92\linewidth]{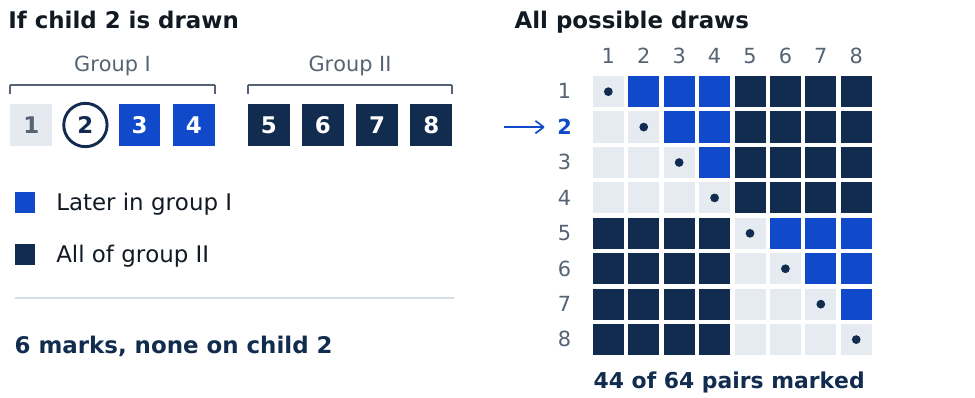}
\caption{Read row 2. Child 2 was drawn, so 3 and 4 are marked along with 5 through 8. In the matrix, rows are draws and columns are possible alternatives. The diagonal dots are never marked. The two dark blocks supply 32 pairs and the blue triangles supply 12 more. Under uniform draws the marked mass is $44/64=11/16$.}
\label{fig:matrix}
\end{figure}

We instead divide the children into two ordered groups. Mark every child in the opposite group. In the chosen group, mark only children later than the one drawn. Continue down the drawn edge. The query for a complete branch is the union of these marks. Figure~\ref{fig:matrix} shows how this trades a few marks for a restriction on which patterns can occur.

For $2n$ equally likely children the two blocks contribute $2n^2$ ordered pairs and the triangles contribute $n(n-1)$. Dividing by $4n^2$ gives $3/4-1/(4n)$. Thus the blocks alone give one half and the triangles add almost a quarter.

Why does this preserve VC dimension two? In any three siblings two lie in one group. Marking the earlier forces marking the later, so a particular two-positive pattern is absent. Pair protection prevents any other copy from supplying that pattern. Across levels, marking a deep edge fixes the earlier decisions in its copy. Yet any competing branch still hits at most one mark, at its first divergence. This last property makes the i.i.d.\ target small even though the adaptive target is large.

\begin{theorem}[Exact split construction]\label{thm:split}
There exists one countable-domain binary class $\mathcal D$ of VC dimension two with
\[
 \Xi_k(\mathcal D)=\rho_k,\qquad
 R_{T,k}(M)+I_T(M)\ge\rho_k
\]
for every $T$, ordered report $M_T$ and cap $k\ge2$. Here $\rho_k$ is $1/2$ for $k=2$, $2/3$ for $3\le k\le6$, and for finite $k\ge7$ equals
\[
 1-\frac{1}{2(l/(l+1)+r/(r+1))},
 \quad l=\lfloor k/2\rfloor,\quad r=\lceil k/2\rceil,
\]
with $\rho_\infty=3/4$. In particular,
\[
 \inf_{I(M)\le a} R_\infty(M)
 =\max\{1/2,3/4-a\}\quad(a\ge0).
\]
\end{theorem}
Here $e_\infty=1/2$ since the binary components already embed identity menus of arbitrary arity (Corollary~\ref{cor:twins} and Appendix~\ref{app:reference}). We take the disjoint union of the split components at all finite branchings with the binary and ternary components of $\F_2$. At cap seven the two groups receive masses $15/31$ and $16/31$, giving $21/31$.

\paragraph{Why two groups?}
Join two children if each marks the other. On the support of a maximizing distribution, a triangle of mutual pairs bounds the value by $2/3$. Without a triangle the total mutual weight is at most $1/4$. Each remaining pair can contribute in only one direction, giving $3/4$ in the limit. Appendix~\ref{app:split} proves the exact finite bound and lifts it from one sibling array to an entire exchangeable record for $\mathcal D$. This gives the sharp bound for sibling arrays with all singletons supplied externally.

\paragraph{From one draw to a random order.}
Fix a horizon $T$. Give every tree edge a distinct color from a large palette and permute the palette uniformly. Conditional on \emph{any} sampled branch, its $T$ colors are uniform without replacement. This remains true with unequal child probabilities. A uniform shift in the finite cover makes the population copy independent of the branch and recoloring. The adaptive mixture therefore already produces a uniform ordering, without shuffling anything.

For the query selected by the branch, the empirical frequency is zero. At each step the expected assigned probability is $p^\top M p$, with $M$ the marking array. The matched population assigns at most $1/m$ to the query, where $m$ is the number of colors. This gives a lower bound on the sum of risks by coupling. Already $11/16>2/3$ in Figure~\ref{fig:matrix}. This uniform example illustrates the gain. The exact finite optimum in Theorem~\ref{thm:split} also allows nonuniform draws.

\paragraph{Why is $3/4$ an upper bound here?}
The lower bound samples only one branch. For an upper bound a policy may jump among copies, revisit edges and choose any kernels. Two incomparable observations identify a unique copy. A random prefix either reveals that copy or leaves a record that can be reduced to a chain by deleting few observations. In a revealed copy the leaves marking a given edge form at most two intervals, so the prefix certificate applies. In an unrevealed copy, two edges can mark one another only across groups at one parent. This recovers the same bipartite bound until the chain leaves the candidate branch. After that departure only one exceptional positive can remain comparable with the chain.

The argument gives an observable score. Inspect the prefix gaps for revealed copies and the number of deletions for the others. Return one on a failed inspection and $\rho_k$ plus a vanishing tolerance otherwise (Appendix~\ref{app:split}). The test uses the tree structure and the record alone, enumerating a finite cover on each component.

Figure~\ref{fig:stakes} compares the root paths, the three-child example $\F_2$, the two groups $\mathcal D$ and the full cover $\F_{\mathrm{perm}}$. By Theorem~\ref{thm:criterion}, each increase in the figure is also the smallest i.i.d.\ error allowance that restores the original worst-case risk. At VC dimension two even the full collection of persistent binary tests can agree while the adaptation costs differ at every finite cap (Corollary~\ref{cor:twins}).

\section{What the score tells us about order}
For an ordered report let $C_T$ be its largest expected distance from the empirical vector under a uniform ordering of any fixed histogram. This is a statement about each histogram, including those extremely unlikely under a product law.
\begin{corollary}[Uniform reordering]\label{cor:orbit}
For any $\F\subseteq[0,1]^X$ on countable $X$ and $a\ge0$,
\[
 \inf_{\limsup_T C_T(M)\le a}R_k(M)
   =\max\{e_k,\Xi_k-a\}.
\]
The same value holds if the expectation is maximized over laws $Q$ with $\operatorname{KL}(Q\Vert Q^\circ)\le h_T$ for any nonnegative $h_T=o(T)$, where $Q^\circ$ uniformly shuffles the observations.
\end{corollary}
Here $\Xi_{q,k}$ retains the same definition. The score proof uses only boundedness. Coupling each policy to its own empirical vector under the pooled exchangeable law gives $\Xi_{T,k}\le R_{T,k}+C_T$. The conditional shuffle argument above gives the reverse limiting bound. Appendix~\ref{app:entropy} treats nonuniform orders. The empirical comparison requires no VC bound. Converting it into population accuracy requires uniform i.i.d.\ convergence.

\begin{theorem}[Local formula]\label{thm:local}
Let $\F=\bigcup_j\F_j$, with binary queries in $\F_j$ vanishing outside $C_j$. If every $r$ distinct points lie together in at most $M$ indexed sets $C_j$, for fixed positive integers $r,M$, then on the common alphabet $X$
\[
 \Xi_k(\F)=\lim_{b\to\infty}\sup_j\Xi_{b,k}(\F_j).
\]
\end{theorem}
A short prefix identifies polynomially many local classes. For the rest it suffices to control a few points and the total mass of each domain (Appendix~\ref{app:local}). For example, take all prefixes of ordered lines in finite projective planes of unbounded order. Two points determine a line. The local prefix bounds vanish uniformly, so $\Xi_k=0$ despite infinite Littlestone dimension and no uniform finite bracketing bound. The order of the supremum and limit matters for the finite components of Theorem~\ref{thm:split}.

\section{The limit of deterministic-path adaptation}
\begin{theorem}[Exact deterministic-path trade-off]\label{ext:thm:pareto}
For clipped reports $M=(M_T)$ with pointwise path discrepancy $A(M)=\sup_{x\in X^{\mathbb N}}\limsup_T\E_{\mathrm{seed}}\norm{M_T(x_{1:T})-e_{x_{1:T}}}_\infty$, every $a\ge0$ satisfies $\inf_{M:A(M)\le a}R_k(M)=\max\{e_k,B_k-a\}$, identically under a uniform deterministic-record bound of $a$.
\end{theorem}
\begin{proof}
Always $R_k(M)\ge e_k$. Appending length-$(T-n)$ laws of deviation $\ge(T-n)(B_k-\zeta)$ after a deterministic length-$n$ prefix gives $\E\|M_T-e_X\|_\infty\ge(1-n/T)(B_k-\zeta)-R_k(M)-\zeta$; iterating deterministic extensions as $\zeta,n/T\downarrow0$ builds one path forcing $R_k(M)\ge B_k-a$. Projecting the block bases of Appendix~\ref{app:tilted} onto $[e_X-a,e_X+a]\cap[0,1]$ and applying \eqref{eq:projection} with both upper-tail bounds from Appendix~\ref{app:background} matches $\max\{e_k,B_k-a\}$.
\end{proof}

\section{What to keep in a log}
For path queries, start a fresh histogram after a short initial sample. The first histogram groups paths that agree on everything seen so far. The second measures how often later observations separate paths in each group. This is the information that disappears when we pool the counts. For thresholds and halfspaces, the same two summaries implement the switch whenever the base estimator uses only counts (Theorem~\ref{ext:thm:orderadapt}). A single histogram suffices for the guarantee when the i.i.d.\ support size satisfies $s_T=o(T)$ (Proposition~\ref{prop:support-growth}).

\paragraph{Open problems.}
How large can the cost of consistency be at VC dimension two? Our sibling construction reaches error $3/4$ from a baseline of $1/2$. A general answer would tell us whether still larger errors can hide in a fully ordered log. A second question is computational. Can we decide when $\Xi_k\le e_k$ directly from the geometry of the query class, or compute the block scores in time polynomial in $d$ and $T$? Finally, what support growth first makes the split necessary? For unrestricted choices on paths, the thresholds $0.225$ and $0.628$ in Corollary~\ref{cor:prop-support} differ because of a union bound over adaptive discovery slots (Appendix~\ref{app:discovery}).
\paragraph{Acknowledgments.}
The authors used ChatGPT, Codex, Claude and Gemini in developing the ideas, exploring proofs, reviewing literature, preparing the manuscript and writing verification code. The authors are responsible for all content.

\appendix
\section*{Notation guide}
\begin{center}\small
\begin{tabular}{@{}lp{.54\textwidth}@{}}\toprule
Symbol & Meaning\\\midrule
$X,\F,T,k$ & Domain, query class, horizon, conditional support cap\\
$P,\mu_t,\mathcal L_{T,k}$ & Joint law, conditional kernel, admissible adaptive family\\
$e_X,m_P,\Delta(P,x)$ & Empirical mean, average predictable mean, pathwise deviation $\|e_x-m_P(\cdot;x)\|_\infty$\\
$U_{T,k},B_k,B$ & Worst expected absolute deviation sum and normalized limits ($B=B_\infty$)\\
$\mathcal E_{T,k},e_k,\mathcal R_{T,k}(\delta)$ & Ordered expected minimax risk, asymptotic limit, fixed-confidence radius\\
$\mathcal E^{\mathrm{perm}}_{T,k},e_k^{\mathrm{perm}},\Delta_k^{\mathrm{iw}}$ & Order-blind minimax risk, limsup, infinite-width chronology gap\\
$\ell_k,u_k,L_k,\gamma_k$ & Root-path risk, universal upper envelope, histogram lower bound on $\G_*$, $1-1/k$\\
$b_k,c_k,g_\pm$ & Root-path slope, quadratic factor $(k-1)/(2k)$, positive/negative local envelopes\\
$\tau_\nu,\theta_\nu$ & First side-tree hit time in $S_\nu$ and pre-hit fraction $\min(\tau_\nu,T)/T$\\
$D,D_T,D_{T,n},D_T^{\mathrm{disc}},D_{T,\Pi}$ & Observable deviation certificate radii (finite set, prefix split, discovery, partition)\\
$\widetilde M_T,B_T,a_T$ & Projected report, base report, prefix-certificate switch threshold\\
$d,\Lambda_T,\Pi_{\mathcal W}(T),r_T,\varepsilon_n$ & Coordinate or feature dimension ($\R^d$), log-bracket budget, width trace bound, trace threshold, validation slack\\
$K_T,s,s_T,I_{T,s},\psi(x)$ & Distinct-item discovery count, i.i.d.\ support size, restricted i.i.d.\ risk, $x+\sqrt{x(\log 2)/2}$\\
$\F_{\mathrm{perm}},\F_2,\mathcal H_r,\tau_e$ & Permutation-cover classes ($\VC=3,2$, max branching $r$) and shift in $\mathcal G=S_3^{(S_3^E)}$\\
$\Xi_{q,k},\Xi_k,S_q$ & Exchangeable-mixture component deviation at block length $q$, limit, dual block score\\
$R_{T,k}(M),I_T(M),R_k(M),I(M),A(M)$ & Finite-horizon and asymptotic adaptive/i.i.d.\ risks and deterministic-path discrepancy\\\bottomrule
\end{tabular}
\end{center}
\section{Reference geometry and elementary concentration}\label{app:background}

\paragraph{Uniform concentration by blocks.}\label{thm:rank}
The following direct argument avoids any rank-based concentration theorem. For $0\le b\le1$ put
\[
 W_{T,k}^{b}=\sup_P\E\sup_f\sum_t(bf(X_t)-\mu_t(f)),\qquad G_{b,k}=\lim_T W_{T,k}^{b}/T.
\]
The tilted values and $U_{T,k}$ are subadditive by conditioning on the first block. For either payoff (tilted or absolute), let $V_n$ be its worst expected block supremum at length $n$. Fix $n$ and partition a length-$T$ record into $j=\lfloor T/n\rfloor$ blocks and a remainder. The full supremum is bounded by the sum of block suprema plus $n$. Each block supremum $Z_i$ is bounded in $[-n,n]$ and its conditional expectation given the previous blocks is at most $V_n$. Conditional Hoeffding shows that $\sum_{i=1}^j Z_i/(jn)$ exceeds $V_n/n+\epsilon$ with probability at most $\exp(-j\epsilon^2/2)$. Choose $n$ with $V_n/n$ within $\epsilon$ of its infimum over lengths. This proves uniformly vanishing upper tails at any fixed slack above $B_k$ or $G_{b,k}$, and boundedness yields the corresponding expected-excess bounds. Conversely, for absolute deviation choose near-maximizing laws with normalized expectation at least $B_k-o(1)$. If $Z_T$ is the normalized absolute deviation under these laws, the upper-tail result gives $\E(Z_T-B_k)_+\to0$. Since $\E Z_T\ge B_k-o(1)$, also $\E(B_k-Z_T)_+\to0$. Thus every level strictly below $B_k$ is exceeded with probability tending to one. No rank certificate or persistent-template theorem is needed for these asymptotic tails.

\subsection{Ordered risk and near-optimal reports}\label{app:tilted}
For completeness we record the block-averaging facts used in the adaptation proofs. For each record and query, averaging a clipped randomized report over its common seed preserves available inputs and, by convexity followed by the supremum, cannot increase expected loss; on a countable domain the averaged report has measurable loss, so deterministic block reports suffice for expected minimaxity. Concatenating two reports and averaging with their length weights gives subadditivity of $T\mathcal E_{T,k}$ by conditioning at the block boundary, so $e_k=\inf_T\mathcal E_{T,k}$. For a fixed near-optimal block length $n$, the average of repeated block losses has conditional mean at most $\mathcal E_{n,k}+\epsilon$ with each block loss in $[0,1]$; conditional Hoeffding and a remainder of at most $n/T$ yield uniformly vanishing upper tails above $\mathcal E_{n,k}+\epsilon$, and a diagonal choice of block lengths gives ordered reports with upper tails above $e_k$ and expected risk converging to $e_k$.

\section{Where chronology matters}\label{sec:chronology}
\subsection{A single example at all finite caps}
Attach a disjoint countably branching side tree $S_\nu$ at each finite word $\nu$ of a countably branching trunk, with trunk edges $t_e$ and side edges $s_{\nu',e}$ ($e$ nonempty). With prefix order $\preceq$, define $\G_*=\{f_{\nu,\beta}\}$ over finite $\nu$ and infinite $\beta$:
\[
 f_{\nu,\beta}(t_e)=\one\{e\preceq\nu\},\;
 f_{\nu,\beta}(s_{\nu',e})=\one\{\nu'=\nu\}\one\{e\not\preceq\beta\}.
\]
On the trunk $f_{\nu,\beta}$ is a path; on its active side tree $S_\nu$ it is a complemented path, calling for a different intercept once a hit in $S_\nu$ reveals $\nu$. Incomparable side edges shatter pairs (using an inactive $S_{\nu'}$ for $00$), whereas triples cannot be shattered since positives in distinct side trees never coexist, a side positive fixes the trunk, and in one $S_\nu$ any triple has comparable edges or omits a singleton positive ($\VC(\G_*)=2$).
\begin{theorem}[One class for all support caps]\label{ext:thm:allk}
The fixed countable-domain binary class $\G_*$ satisfies $\VC(\G_*)=2$, $B(\G_*)=1$, $e_k(\G_*)=\ell_k$, and, for every finite $k\ge3$,
\[
 e_k^{\mathrm{perm}}(\G_*)\ge L_k:=\frac12-\frac1{4k}-\frac{k}{8(k^2-1)}>\ell_k.
\]
Moreover, $\mathcal E_{T,k}^{\mathrm{perm}}(\G_*)\ge L_k$ for all $T\ge1$, and strict separation $\mathcal E_{T,k}(\G_*)<\mathcal E_{T,k}^{\mathrm{perm}}(\G_*)$ holds for all $T\ge C_1 k^2\log k$.
\end{theorem}
At $k=3,4$, $(e_k,L_k)$ equals $(5/9-1/(3\sqrt3),71/192)$ and $(19/48,97/240)$ on $\G_*$.

\paragraph{Ordered upper bound: one intercept switch.} Fix $k\ge3$, $b=b_k$, $r=\ell_k$. With $\tau_\nu=\inf\{t:X_t\in S_\nu\}$ ($\infty$ if unhit) and pre-hit fraction $\theta_\nu=\min(\tau_\nu,T)/T$, clip
\[
 M_T(f)=be_X(f)+(r-g_+)\theta_\nu+(r-g_-)(1-\theta_\nu).
\]
Before $\tau_\nu$, observations match the trunk path extended by zero up to conditional mass $q_t(\nu)=\mu_t(S_\nu)$; after $\tau_\nu$, $X_{\tau_\nu}$ reveals $S_\nu$ and $\nu$, leaving a complemented path in $S_\nu$ with frozen non-ancestral coordinates whose signed local envelopes at intercept $r-g_-$ still have conditional mean $\le r$ (Lemma~\ref{lem:frozen}). For fixed $t_0\in[T]\cup\{\infty\}$, write $Z_t^{\mathrm{pre},\pm}$ ($t<t_0$) and $Z_t^{\mathrm{post},\pm}(X_{t_0})$ ($t>t_0$, zero if $t_0=\infty$) for these adapted range-$2$ envelopes; omitting $t_0$, any query with $\tau_\nu=t_0$ has signed unnormalized error at most
\[
 \sum_{t<t_0}Z_t^{\mathrm{pre},\pm}+\sum_{t>t_0}Z_t^{\mathrm{post},\pm}(X_{t_0})
 +\sum_{t<t_0}q_t(\nu)+2.
\]
Hoeffding over signs and $T+1$ values of $t_0$ bounds the first two sums by $Tr+T\epsilon$ outside probability $2(T+1)e^{-T\epsilon^2/2}$. Assigning each newly supported side tree to one of $\le kT$ predictable first-appearance slots $j$ and running the nonnegative supermartingale $\prod_{t=j}^u[\one\{X_t\notin S_\nu\}/(1-q_t(\nu))]$ (killed at hits or $q_t=1$) yields $\Prb\{\exists\nu:\sum_{t<\tau_\nu,t\le T}q_t(\nu)>\lambda\}\le kTe^{-\lambda}$ by Ville's inequality; setting $\lambda=2\log T$ and $\epsilon=2\sqrt{\log(T+1)/T}$ gives $\mathcal E_{T,k}(\G_*)\le\ell_k+O(\sqrt{(\log T)/T}+k/T)$, proving $e_k(\G_*)=\ell_k$ and finite-horizon separation at $T\ge C_1 k^2\log k$ (Appendix~\ref{app:reference}).

\paragraph{How a histogram erases the first visit.}
Write $T_i$ for a trunk observation and $S_i$ for a side observation. The orders $T_1,T_3,S_2,S_4$ and $T_1,S_2,T_3,S_4$ have the same histogram, yet the intercept above switches at step three in one and step two in the other. The construction matches the entire joint law of $(\nu,\beta)$ and the indexed observations while changing that first visit. In the low world we run all trunk draws first. In the high world we use a mixed menu immediately and allow a heavy draw in a side menu to reproduce an old trunk edge.

All random choices of menu labels, including the heavy point and its depth, are fixed in the mixture component before the draws. Each resulting kernel therefore has at most $k$ outcomes. Fix alphabet $[k]$, $h=k-1$, $p_0=1/2$, $y=1/(k+1)$, $z=(1-p_0)(1-y)$, and $\kappa=p_0/(1-z)$, preassigning hidden arrays.

\emph{Low world.} First mark each index $i\in[T]$ trunk independently with probability $p_0$, growing $\nu\in[k]^T$ by uniform child draws at trunk indices and hidden uniform letters elsewhere; then traverse $S_\nu$ in $T$ length-$k$ blocks (silent at trunk indices, and at side indices offering depth-$1$ mass $1-y$ on the guide and $h$ light masses $y/h$ at depths $2,\ldots,k$ that flip uniformly). Running all trunk draws first gives $m_-=p_0/k+(1-p_0)ky^2/[2(k-1)]$. 

\emph{High world.} Preselect a uniform $\nu\in[k]^T$ and at each index $i$ traverse a length-$k$ guide in $S_\nu$ offering $h$ depth-$1$ sibling edges as light points (mass $z/h$, replacing the first guide letter by the sampled sibling and zeroing only that edge) and one heavy point of mass $1-z$ outputting the stale trunk edge $t_{\nu_{\le i}}$ with probability $\kappa$ and otherwise a uniform sibling at depth $2,\ldots,k$ (all menu labels $1$), giving $m_+=1-z^2/(k-1)$. Since $(1-z)\kappa=p_0$ and $(1-z)(1-\kappa)=(1-p_0)y$, indexing $O_i$ by $i$ matches the joint law of $(\nu,\beta,(O_i)_{i\le T})$, giving $\mathcal E_{T,k}^{\mathrm{perm}}(\G_*)\ge(m_+-m_-)/2=L_k$.

\subsection{The maximal advantage}
\begin{corollary}[Self-contained infinite-width chronology bounds]\label{ext:cor:chronology}
Let $\Delta_k^{\mathrm{iw}}$ be the supremum of $e_k^{\mathrm{perm}}-e_k$ over binary classes with infinite directional isolation width. Then $\Delta_1^{\mathrm{iw}}=\Delta_2^{\mathrm{iw}}=\Delta_\infty^{\mathrm{iw}}=0$, and for every finite $k\ge3$, $L_k-\ell_k\le\Delta_k^{\mathrm{iw}}\le u_k-\ell_k$, so $\liminf_k k\Delta_k^{\mathrm{iw}}\ge1/8$ and $\limsup_k k\Delta_k^{\mathrm{iw}}\le1/4$.
\end{corollary}
\begin{table}[htbp]
\centering\small
\caption{Self-contained bounds on the maximal infinite-width chronology gap $\Delta_k^{\mathrm{iw}}$ (Corollary~\ref{ext:cor:chronology}).}\label{ext:tab:gap}
\begin{tabular}{rcc}\toprule
$k$ & Lower bound $L_k-\ell_k$ & Upper bound $u_k-\ell_k$\\\midrule
3 & 0.006686 & 0.014886\\
4 & 0.008333 & 0.020833\\
10 & 0.007179 & 0.017027\\\bottomrule
\end{tabular}
\end{table}

\section{Local envelopes for the stopped family}\label{ext:sec:chronology}
\begin{lemma}[A path with frozen coordinates]\label{lem:frozen}
Let a binary class on a finite menu consist of root paths on a tree (finite or infinite), with any additional fixed included coordinates and fixed excluded coordinates. For a menu of at most $k$ points, $k\ge3$, and $b=b_k$, the expected pointwise positive tilted envelope is at most $g_+=b-1/k$ and that of its complement is at most $g_-=c_k b^2$. This holds also for any nonempty subclass of such paths.
\end{lemma}
\begin{proof}
For any binary class, at a point of mass $p_x$ the positive tilted score is bounded by $(b-p_x)_+$. If all masses are active their sum is bounded by $b-1/k$; otherwise, for active mass $z$, Cauchy--Schwarz bounds it by $bz-z^2/(k-1)$. At $b=b_k$ the two bounds coincide (the quadratic maximizer is $z=b(k-1)/2$). This proves the first assertion.

For the complement let $P^*$ maximize the mass of a path augmented by all fixed included coordinates, and write its mass as $1-u$. Such a maximizer exists on a finite menu because only finitely many traces are possible. A point outside $P^*$, including every fixed excluded coordinate, has complement tilted envelope at most $b-u$; a fixed included coordinate has envelope exactly $-u$, since it cannot be avoided. For a variable point $x$ in $P^*$ let $w_x$ be the total mass of variable points at and below $x$ on $P^*$ (including $x$). Every path avoiding $x$ avoids all these points; every path containing $x$ has mass at most $1-u$. Hence at a variable point in $P^*$ the complement envelope is at most $-u+(b+u-w_x)_+$. This argument uses only the suffix property of the variable path and never supposes that a fixed coordinate is an ancestor. If $u\ge b$, all envelopes are nonpositive. Otherwise, averaging the bounds gives
\[
 u(b-1)+\sum_{x\in P^*\ \mathrm{variable}}p_x(b+u-w_x)_+.
\]
The active variable points are a suffix of the ordered supported variable points. There are at most $k-1$: if $u>0$ one menu point lies outside $P^*$; if $u=0$ and there is a supported fixed included coordinate, that coordinate is inactive; otherwise the first variable point has suffix mass one and is inactive. For active mass $t$, the weighted suffix sum is at least $(t^2+\sum_{\mathrm{active}}p_x^2)/2\ge kt^2/[2(k-1)]$ (expand pairs). Thus the last display is bounded by $u(b-1)+c_k(b+u)^2$. Since $0\le u<b$ and $b(1+3c_k)\le1$ at $b=b_k$, this is at most $c_k b^2$. The slope condition is immediate for $k=3$ ($b<1/2,c_k=1/3$) and for $k\ge4$ ($b\le1/3,c_k\le1/2$). This proves the lemma.
\end{proof}
\subsection{Self-contained reference-risk calculation}\label{app:reference}
For any binary menu law $p$, both signed tilted envelopes are bounded by
\[
 G_k^+(b)=\max\{b-1/k,\ \max_{0\le z\le1}(bz-z^2/(k-1))\}.
\]
Indeed a positive observed label forces conditional mean at least $p_x$, giving the pointwise upper bound $(b-p_x)_+$; split according to whether all menu points are active. The symmetric affine report of intercept $(1-b)/2$ has risk at most $(1-b)/2+G_k^+(b)+o(1)$ by bounded martingale concentration. Substituting $b=b_k$ for $k=2,3$ and $b=1/(k-1)$ for $k\ge4$ gives $u_k$. On root paths Lemma~\ref{lem:frozen} gives the sharper order-blind affine report with intercept $\ell_k-g_+$ and slope $b_k$ for $k\ge3$. For $k=2$, $u_2=\ell_2$. These bounds have uniformly vanishing upper tails at fixed positive slack. At infinity the constant $1/2$ suffices, and at $k=1$ deterministic kernels give zero risk.

Here is a short verification of the matching reference lower bound using only identity menus. Assume arbitrarily deep identity trees of arity $m\ge k+1$ (complement queries if necessary). Choose $b=b_k$, $h=k-1$, $z=bh/2$, $v=bh/k$. Within each block choose one observation as follows; all hidden guide letters, modes, menus and potential continuations are preassigned in the component law. Low mode~$\mathsf{A}$ draws uniformly from $k$ siblings and follows the observed branch; low mode~$\mathsf{Z}$ draws from $h$ active siblings of total mass $z$ and one zero-dummy of mass $1-z$. Follow an active draw; on the dummy draw follow a uniformly selected unused branch. Choose $\mathsf{A}$ with probability $(1-v-z)/(1-z)$, which lies in $[0,1]$ since $v\le1-z$. Mode~$\mathsf{A}$ has observed label one and target $1/k$; mode~$\mathsf{Z}$ has label-one probability $z$ and mean target $z^2/h$. The two modes have the same tilted value $b-1/k=hb^2/4$. Their mixture therefore has mean target $1/k-bv$ and label-one probability $1-v$.

In the high experiment choose a uniform guide of length $k$ and present its $k$ consecutive outgoing points, with mass $1-v$ at the first and $v/h$ at each remaining point. On the first draw follow the guide; at a later draw change its outgoing letter uniformly to a different one and fill the rest uniformly. The earlier points remain positive, the selected later point is negative, and no condition on off-path labels is needed. The mean target is at least $1-v^2 k/(2h)=1-c_k b^2$; the label-one probability is $1-v$. The mean gap is at least $1-1/k+c_kb^2=2\ell_k$.

Hide the location of each gadget by a uniform start in $[N]$ inside a block of length $N+k$, with independent uniform silent letters. Conditional on the observed label, the completed block word is uniform in either experiment; conditional on the word and observation depth, its observed type equals the outgoing letter for label one and is uniform among the other $m-1$ types for label zero. For low menus this follows by uniform choice of the ordered distinct sibling types; for the high menu it follows by the uniform flip. The observation depth is the start in the low experiment and the start plus an offset between zero and $k-1$ in the high experiment, independent of the start and of the completed word conditional on the label. The total variation of these depth laws is at most $(k-1)/N$. The record of completed word, observed depth and type determines the observation via the tree and the terminal query via a fixed leaf witness. Concatenate $T$ such blocks: conditional on the earlier words the same comparison holds, so joint record distance is at most $T(k-1)/N$. Each fixed hidden array gives admissible kernels (distinct points along a guide follow from the identity constraints). Bounded reports and the visible-input triangle inequality, now for the entire ordered record, yield $\mathcal E_{T,k}\ge\ell_k$ by $N\to\infty$. Thus root paths, whose identity menus are arbitrary children, have exact $e_k=e_k^{\mathrm{perm}}=\ell_k$; $\ell_k\to1/2$ gives the unrestricted value, and $\ell_2=u_2$ gives $\Delta_2^{\mathrm{iw}}=0$ (alongside $\Delta_1^{\mathrm{iw}}=\Delta_\infty^{\mathrm{iw}}=0$). The same lower bound applies to the trunk of $\G_*$ and to every infinite-width binary class.

\paragraph{Application to the first hit and finite-horizon separation scale.} The trunk family is a root path with fixed zero coordinates on the side trees. After a hit in $S_\nu$, take the complement of the original query family: its variable points are path edges in that side tree, its fixed included coordinates are trunk edges off $\nu$ and edges of other side trees, and its fixed excluded coordinates are trunk edges on $\nu$. Lemma~\ref{lem:frozen} accommodates these non-ancestral fixed coordinates and gives the reversed pair of signed envelopes. In Section~\ref{sec:chronology}, clipping $M_T$ to $[0,1]$ bounds its expected uniform loss at any horizon $T\ge2$ by
\[
 \mathcal E_{T,k}(\G_*)\le \ell_k+\epsilon+\frac{2+2\log T+k}{T}+2(T+1)e^{-T\epsilon^2/2}.
\]
Setting $\epsilon=2\sqrt{\log(T+1)/T}$ makes the last term $2/(T+1)<2/T$, so $\mathcal E_{T,k}(\G_*)-\ell_k\le 2\sqrt{\log(T+1)/T}+(k+4+2\log T)/T$. Since $\mathcal E_{T,k}^{\mathrm{perm}}(\G_*)\ge L_k$ at every $T\ge1$ and $L_k-\ell_k=1/(8k)+O(k^{-3/2})=\Theta(1/k)$, strict finite-horizon separation $\mathcal E_{T,k}(\G_*)<\mathcal E_{T,k}^{\mathrm{perm}}(\G_*)$ holds for all $T\ge C_1 k^2\log k$. This sufficient horizon comes from controlling the concentration error at scale $1/k$ uniformly over the possible stopping times.

\paragraph{Gap and asymptotic order.} Multiplying $L_k-\ell_k$ by $k(k-1)$ gives $(k^2-2)/(8(k+1))-(1-1/\sqrt k)^2$. This is positive for $k=3,4,5$ by substitution; for $6\le k\le9$ the first term is at least $17/28>4/9$, and for $k\ge10$ it exceeds one. Expansions give $\ell_k=1/2-1/(2k)+O(k^{-2})$, $L_k=1/2-3/(8k)+O(k^{-3})$, $u_k=1/2-1/(4k)+O(k^{-2})$. Hence the constructed gap has leading coefficient $1/8$, proving Corollary~\ref{ext:cor:chronology} internally. The class $\G_*$ has $B=1$ since its trunk alone admits arbitrary arity identity menus.

\paragraph{Optimizing the histogram construction.} The histogram experiment in Theorem~\ref{ext:thm:allk} works for any $0<p_0,y<1$ with $z=(1-p_0)(1-y)$ and $\kappa=p_0/(1-z)$. Put $u=1-p_0$. Twice the gap between $1/2$ and the lower bound is
\[
 F(u,y)=\frac{1-u}{k}+\frac{u k y^2/2+u^2(1-y)^2}{k-1}.
\]
For fixed $u>0$, minimize at $y=2u/(k+2u)$ to obtain $(1-u)/k+ku^2/[(k-1)(k+2u)]$, which is strictly convex in $u$ and minimized at $u=(k/2)(k/A_k-1)\in(0,1)$ ($A_k=\sqrt{k^2-2k+2}$, $y=1-A_k/k$):
\[
 e_k^{\mathrm{perm}}(\G_*)\ge L_k^{\mathrm{opt}}:=\frac12-\frac1{2k}+\frac{k-A_k}{4(k+A_k)},
\]
with $k(L_k^{\mathrm{opt}}-\ell_k)\to1/8$; determining the exact asymptotic constant of $\Delta_k^{\mathrm{iw}}$ remains open.

\paragraph{Finite alphabets suffice at a fixed cap.} Restricting the trunk and side trees of Theorem~\ref{ext:thm:allk} to alphabet $[k]$ leaves the proof unchanged (in particular a ternary tree suffices at $k=3$); the single countable-branching class $\G_*$ works simultaneously for all $k\ge3$.

\subsection{Beyond path queries}\label{app:identity-adapt}
The finite-horizon sum lower bound of Theorem~\ref{thm:iid-order} requires only identity menus of arity $k$ at arbitrarily large finite depths, in $\F$ or $1-\F$: on a depth-$N$ identity tree, couple the uniform i.i.d.\ law on a leaf's $N$ selected path points with the adaptive experiment that preselects the sorted depth counts $(C_j)$ and silent letters, offering the identity menu at the first draw of each occupied depth and repeating the chosen point $C_j-1$ times (targets $1$ and $1-\gamma_k K/T$, or complements). For affine halfspaces in dimension $d\ge2$, presenting $(x_i,a_0x_i+b_0+\epsilon x_i^2)$ on $\Q^2$ and raising the tangent at $x_i$ by $0<\delta<\epsilon\min_{j\ne i}(x_i-x_j)^2$ constructs persistent identity trees of every arity. At $k=\infty$, the explicit constant base $B_T\equiv1/2$ projected onto $[e_X-a,e_X+a]\cap[0,1]$ attains the histogram frontier $\max\{1/2,1-a\}$, whereas Theorem~\ref{ext:thm:orderadapt}'s linear-threshold prefix switch with $B_T\equiv1/2$ gives explicit ordered adaptation at $1/2$ (including on $\R^d$ via rational approximations of order $n^{-2}$ and intercept shifts of order $n^{-1}$).

\section{Adaptation to benign laws and a sharp trade-off}\label{ext:sec:adapt}
\subsection{Uniform i.i.d. adaptation for ordered-coordinate classes}
Given $d\ge1$ fixed maps $z_i:X\to S_i$ into totally ordered sets and a collection $\mathcal B$ of $J\le 2^{2^d}$ Boolean functions combining $d$ initial-segment indicators $\one\{z_i(x)\in I_i\}$ (strict or non-strict), the trace count on $m$ points is at most $J(m+1)^d$, giving finite VC dimension.

\paragraph{Countable branching and explicit threshold base.} Ordering initial segments of finite words by inclusion assigns each root-path edge $e$ two fixed cylinder endpoints $e\mapsto(l_e,u_e)$ so path membership is the conjunction of two cuts (for binary root paths, $l_e=e0^\infty$, $u_e=e1^\infty$); thresholds use $d=1$, intervals $d=2$, and rectangles $d=4$. On the full class of thresholds on an infinite countable linear order at $k=\infty$, the closed-form base report $B_T(f)=1/4+e_X(f)/2$ has the following direct upper bound: for a down-set threshold with cumulative mass $F(x)=p(\{z\le x\})$, $\sum_x p_x(b-F(x))_+\le\int_0^1(b-u)_+\,du=b^2/2$ (and likewise for complements), so conditional Hoeffding over a finite $b$-mesh gives $x^2/2-o_P(1)\le m_P(f;X)\le 1-(1-x)^2/2+o_P(1)$ for $x=e_X(f)$, whose midpoint $1/4+x/2$ has maximum half-width $3/8$.

\paragraph{Exact values for thresholds and intervals.}
Consider all initial segments ($d=1$) or all intervals ($d=2$) on an infinite countable linear order, with $k=\infty$.
We show
\[
 B=1-\frac{1}{2d},\qquad
 e_\infty=e_\infty^{\mathrm{perm}}=\frac12-\frac{1}{8d}.
\]
For $0\le b\le1$ write $J_d(b)=d\int_0^{1/d}(b-u)_+\,du$.
The one-step expected supremum of $bf(X)-p(f)$ is at most $J_d(b)$ for thresholds and for intervals containing a fixed anchor.
Indeed, split the latter order at the anchor into two parts, assigning the anchor to one part, and order each part outwards.
The query restricts to an initial segment on each part.
For a draw on part $j$ of mass $p_j$, inclusion requires covering the cumulative mass through that draw.
The expectation is therefore at most $\sum_{j=1}^d\int_0^{p_j}(b-u)_+\,du\le J_d(b)$ by concavity in the upper endpoint.
For complements of thresholds reverse the order.
For complements of arbitrary intervals, exclusion from the interval requires excluding an entire side through the draw.
Representing the draw by a uniform quantile $u$, the complement then has mass at least $\min(u,1-u)$.
This gives $\int_0^1(b-\min(u,1-u))_+\,du=J_2(b)$.
For unrestricted intervals in the positive direction the sum before the first included observation is nonpositive.
Charge one for that observation and use it as the anchor thereafter.
Conditional Hoeffding for the successive pointwise suprema and a union bound over the $T$ possible anchor times give a uniform normalized upper bound $J_d(b)+o_P(1)$ in both directions.
Taking $b=1$ gives the claimed upper bound on $B$.
Taking $b=1/(2d)$ gives risk at most $(1-b)/2+J_d(b)=1/2-1/(8d)$ in the limit for $(1-b)/2+be_X$.

For the lower bounds use $d$ disjoint ordered parts, each with a movable endpoint.
For intervals the two parts point outwards from a common split, so two initial segments together form one interval.
We describe finite experiments in real coordinates.
At fixed horizon all possible points and endpoint choices are finite in number and can be embedded in order in the given domain.
At each step, use the same increasing affine map in both experiments on each part to place its local construction inside the current open range for its endpoint.
After choosing a new center $C_j$, retain the open range of radius $1/4$ about $C_j$ in these local units.
All ranges fit by choosing the affine maps in advance for each parent range.
A terminal endpoint in each final range fixes all previous labels.
For $B$, present $m$ equally spaced points of unit spacing on each part, sampling uniformly among the $dm$ points.
Place the new center half a unit beyond the draw on its part and half a unit before the first point on every other part.
The empirical label is one and the mean predictable mass is $(m+1)/(2dm)$, proving the lower bound as $m\to\infty$.

For recovery, fix $m=2^r-1$ with $r\ge1$.
Independently on each part $j$ and at every step take uniform $S_j\in[N]$, $a_j\in[L]$ and put $h_j=2^{a_j}$.
In the low experiment give each $S_j+i h_j$, $1\le i\le m$, mass $1/(2dm)$.
On one independently uniform part $J$ give $S_J+(m+1)h_J$ mass $1/2$.
Start with all $C_j=S_j$.
Only if a light point $x$ on part $j$ is drawn, change $C_j$ to $x+h_j/2$.
In the high experiment reflect each menu and its center rule about $S_j$ on its own part.
The retained ranges avoid every menu point.
Thus a light draw of index $i$ gives low target mass $i/(2dm)$, a heavy draw gives zero, and the reflected masses are complementary.
The mean targets are $q=(m+1)/(8dm)$ and $1-q$.
All auxiliary choices can be fixed before sampling, giving mixtures of admissible policies whose individual kernels define the targets.

To compare the visible records, couple the drawn part $j$ and its label, independently uniform on $[d]$ and $\{0,1\}$ in both experiments.
The other centers are independent uniform shifts.
Given the part and label, the two laws of $|C_j-x|$ are those of $2^{a_j-1}$ and $2^{a_j+r}$ in some order, at total variation distance at most $(r+1)/L$.
The label fixes the sign of $C_j-x$.
Given a matched distance, the draw in either experiment is a mixture of integer translates of a uniform shift in $[N]$, with translations bounded by $(m+1)2^L$ in magnitude.
Their total variation distance is at most $2(m+1)2^L/N$.
Matching the draw and all centers preserves the same ranges for the next step.
With a fixed terminal endpoint rule, the joint laws of the record and terminal query therefore differ in total variation by at most
\[
 T\left(\frac{r+1}{L}+\frac{2(m+1)2^L}{N}\right).
\]
The two expected losses of any clipped report sum to at least $1-2q$ minus this distance, by comparing its mean outputs on the terminal query.
At fixed $T$ send $N$, then $L$, then $r$ to infinity to obtain the claimed ordered lower bound.

\paragraph{Projective lines: failure of uniform brackets versus finite-Littlestone adaptation.} Uniform brackets for halfspaces and containers are classical~\citep{braverman21,dutta22}; finite VC dimension alone does not yield finite uniform bracketing numbers. Line indicators on the disjoint union of projective planes of prime orders $q$ have $\VC=2$, yet under the uniform law on a plane of $N=q^2+q+1$ points any $r\ge2$ lines have union size $\ge r(q+1)^2/(q+r)$, forcing $\Omega(q)$ brackets at width $1/4$. Nevertheless, any two positive points determine at most one projective line, giving an online rule with at most two mistakes ($\Ldim=2$); symmetrizing against one-step ghost draws $X'_t\sim\mu_t$ and union-bounding over $1+2T+\binom{2T}{2}$ mistake-flip schedules gives $\E\|e_X-m_P\|_\infty=O(\sqrt{(\log T)/T})$ and i.i.d.\ risk $O(T^{-1/2})$ for $e_X$ itself without order or brackets.

\subsection{Rate and confidence guarantees for the empirical decision}\label{app:empirical-rate}

\paragraph{Finite-sample adaptive cost.} Using deterministic upper bounds $H_T,\Pi_{\mathcal W}(T)$, write $x=\sqrt{\Lambda_T/T}$. If $x\ge1/3$, clipping gives risk $\le1\le3x$ and $a_T\le3x$. Otherwise $T>9\Lambda_T$ and $\Lambda_T\ge\log(2T^2)>2$, so $T>18$, $\Lambda_T>6$, and $n=\lceil Tx\rceil\le T/2$. Since $H_n\le H_T$,
\[
 \frac nT\le x+\frac1T,\qquad
 \frac{r_T}T\le\frac{\Lambda_T}n+\frac1T\le x+\frac1T,\qquad
 \frac{N\varepsilon_n}T\le\frac{\sqrt{N\Lambda_T/2}}T\le\frac{x}{\sqrt2},
\]
whence $a_T+2\eta\le(2+1/\sqrt2)x+4/T<3x$ (as $Tx>3\Lambda_T>18$). At $T=1$ use $e_X$ ($C_0\ge1$). For linear thresholds in $\R^d$, $\Lambda_T=O((d+1)^2\log((d+1)T))$, so the sufficient horizon scales quadratically in $d+1$ up to logarithms.

\paragraph{Exchangeable records.}
The prefix missed-trace estimate also holds under every exchangeable law, by conditioning on the full histogram. The endpoint concentration holds in every adaptive component, since training fixes the brackets. A union bound after pooling shows that every ordered-coordinate class of fixed complexity, including paths, has $\Xi_k=0$. This argument is uniform in the particular ordered maps.

\paragraph{Two uses of a certificate.} Theorem~\ref{ext:thm:orderadapt}'s switch satisfies $\|M_T-p\|_\infty\le\|e_X-p\|_\infty+\one\{D_{T,n}>a_T\}$ pointwise on i.i.d.\ data, keeping the $\sqrt{(v+1)/T}$ i.i.d.\ rate free of $\Lambda_T$. Projecting $B_T$ onto $[e_X-D_{T,n},e_X+D_{T,n}]\cap[0,1]$ instead protects every confidence radius within $\eta$ with i.i.d.\ projection risk $O(\min\{1,\sqrt{\Lambda_T/T}\})$, namely $O(\sqrt{(d\log(dT)+\log J)/T})$ and $O((d+1)\sqrt{\log((d+1)T)/T})$.

\paragraph{Why the sample-size dependence is sharp.} With $v_0=\max(1,v)$, sampling $b=\lceil3u^{-2}\log m\rceil$ coordinates distinguishes $m$ empirical-$L_2$ $u$-separated traces, for $m\ge2$ and $0<u\le1$. A singleton needs no separation. If $b<v_0$, then $\log m\le b\log 2$. Otherwise Sauer--Shelah gives $m\le(eb/v_0)^{v_0}$. Either way, $\log m\le 2v_0\log(5e/u^2)$. Indeed, for $m\ge2$ use $b\le 5u^{-2}\log m$ and $\log y\le y/2$ at $y=(\log m)/v_0$. Symmetrizing with an independent sample and random signs, then chaining $2^{-j}$-nets to $2^{-j}<1/\sqrt T$ bounds $\E_{p^{\otimes T}}\|e_X-p\|_\infty$ by $O(\sqrt{v_0/T})$. If one query separates two points, restrict to these points. Under Bernoulli$(1/2\pm[8\sqrt T]^{-1})$ product laws the samples have TV $\le1/4$ and gap $1/(4\sqrt T)$, giving lower bound $3/(32\sqrt T)$.

\subsection{A histogram certificate for growing unknown support}\label{app:discovery}
\paragraph{Proof of the discovery certificate.} For $m\in[T]$ and $a\in\{0,1\}^m$, let $h_t^a(x)=a_j$ if $x$ was the $j$th distinct item seen strictly before $t$ ($j\le m$) and $0$ otherwise. Predictability and Hoeffding over $\sum_{m=1}^T 2^m$ strings give $\sum_t(h_t^a(X_t)-\mu_t(h_t^a))\le\sqrt{(T/2)(m\log2+\log(T/\eta))}$ with probability $\ge1-\eta$; setting $m=K_T$ and $a_j=\one_A(\text{$j$th discovery})$ yields $h_t^a\le\one_A$ and $\sum_t(\one_A(X_t)-h_t^a(X_t))\le K_T$, validating $D_T^{\mathrm{disc}}$ across $[0,1]^X$.

\paragraph{Proportional support and why the endpoints separate.}
For Corollary~\ref{cor:prop-support} take $s=s_T$, $b_T=(s/T)[1-(1-1/s)^T]$, and $x_T=\min\{1,b_T+\sqrt{(\log T)/T}\}$, switching from $e_X$ to Appendix~\ref{app:reference}'s affine base when $K_T/T>x_T$; concavity ($\E K_T\le Tb_T$) and bounded differences ($\Prb(K_T/T>x_T)\le T^{-2}$) give i.i.d.\ rate $O(T^{-1/2})$ and adaptive limsup at most $\max\{\ell_k,\min(1,\psi(h(c)))\}$. Let $c_*(k)$ be the supremum of $c$ for which an i.i.d.-consistent histogram report on $s_T=\max(1,\lfloor cT\rfloor)$ can attain $R_k=\ell_k$. Then
\[
 0<h^{-1}(\psi^{-1}(\ell_k))\le c_*(k)\le h^{-1}(\ell_k/\gamma_k)<1,
\]
with bisection endpoints:
\begin{center}
\begin{tabular}{@{}lrrrr@{}}\toprule
Adaptive cap $k$ & 2 & 3 & 4 & $\infty$\\\midrule
Lower endpoint $h^{-1}(\psi^{-1}(\ell_k))$ & .10351 & .14171 & .16052 & .22503\\
Upper endpoint $h^{-1}(\ell_k/\gamma_k)$ & .84364 & .73046 & .68941 & .62750\\\bottomrule
\end{tabular}
\end{center}
At $k=\infty$, $\ell_\infty/\gamma_\infty=1/2=\ell_\infty$, so without the radical term in $\psi(x)=x+\sqrt{x(\log 2)/2}$ the lower endpoint $h^{-1}(\ell_\infty)$ would equal $.62750$. Even on root paths (at most $m+1$ static traces on $m$ fixed edges), an adaptive policy chooses \emph{which} edge enters discovery slot $j$ after observing prior outcomes, realizing all $2^m$ slot-index bit strings across adaptive trees; narrowing $[.22503,.62750]$ therefore requires a class-specific discovery certificate or multi-path coupling.

\subsection{Histogram certificates on measurable partitions and implementation}\label{app:partition-sec}
On a standard Borel domain $X$, assume Borel queries and measurable losses for the base and projected reports whenever expectations are used. Consider a deterministic finite Borel partition $\Pi=\{C_1,\ldots,C_N\}$ with $\operatorname{osc}_C f=\sup_C f-\inf_C f$:
\begin{proposition}[A partition certificate]\label{prop:partition}
Define
\[
 D_{T,\Pi}(\eta)=\min\{1,\sup_{f\in\F}\sum_{C\in\Pi}\widehat P_T(C)\operatorname{osc}_C f+\sqrt{(N\log 2+\log(1/\eta))/(2T)}\}.
\]
The event $\sup_{f\in\F}|e_X(f)-m_P(f;X)|\le D_{T,\Pi}(\eta)$ contains a measurable event of probability $\ge1-\eta$ under every adaptive law; for $N_T=o(T)$ and $\log(1/\eta_T)=o(T)$ ($\eta_T\to0$), projection preserves histogram access and asymptotic minimaxity while achieving consistency whenever $\E\sup_{f\in\F}\sum_{C\in\Pi_T}\widehat P_T(C)\operatorname{osc}_C f\to0$.
\end{proposition}
\begin{proof}
Applying Theorem~\ref{ext:thm:certificate} to the $N$ cells bounds empirical-to-predictable cell TV by $\varepsilon_\Pi=\sqrt{(N\log2+\log(1/\eta))/(2T)}$ with probability $\ge1-\eta$; cellwise envelopes $l_f\le f\le u_f$ give $|\bar P_T(f)-\widehat P_T(f)|\le\varepsilon_\Pi+\widehat P_T(u_f-l_f)$ simultaneously, with Borel measurability via $\ell_1$-continuity in cell frequencies.
\end{proof}
\paragraph{Continuous domains and why empirical Rademacher complexity is not an adaptive certificate.} On $[0,1]^d$ partitioned into $m^d$ grid cells ($m\to\infty$, $m^d=o(T)$), $\kappa_L$-Lipschitz queries have oscillation $\le\kappa_L\sqrt d/m$, while $r$ coordinate cuts or affine halfspaces oscillate only on boundary strips/slabs of vanishing mass for a fixed law with nonatomic marginals for the cuts or an absolutely continuous law for halfspaces. For varying laws the corresponding boundary masses must vanish uniformly; Theorem~\ref{ext:thm:orderadapt}'s prefix certificate likewise extends directly to Borel features in $\R^d$ and pointwise-separable classes with explicit bases (e.g.\ closed halfspaces on $\R^d$ with $B_T\equiv1/2$). By contrast, worst-case empirical Rademacher complexity is $O(\sqrt{(v\log T)/T})$ on \emph{every} record of a $\VC=v$ class even when $\Ldim=\infty$ and predictable deviation is $\Omega(1)$, and Theorem~\ref{thm:vc-boundary} rules out universal finite-VC certificates at $\VC\ge2$.

\paragraph{Computing the brackets.} Discovery counts take $O(T)$ expected hashing time, and ordered-cut marginal gap maxima take $O(dT\log T)$ comparisons. For linear thresholds in $[-1,1]^d$, instead of enumerating $(n+2d)^{d(d+1)}$ vertex $(d+1)$-tuples, forming the \emph{bottom-vertex triangulation}~\citep[Section~6.5]{matousek02} of the arrangement of $n+2d$ training and facet hyperplanes---recursively coning each face's lexicographically smallest vertex over its opposite facets---decomposes all faces into $O_d((n+2d)^d)$ canonical simplices determined by $X_{1:n}$. Every $\theta\in[-1,1]^d$ lies in the relative interior of one canonical simplex whose zero-training width indicator belongs to the same $(d+1)$-vertex width class $\mathcal W$ ($\Pi_{\mathcal W}(T)\le(T+1)^{2(d+1)^2}$), preserving Theorem~\ref{ext:thm:orderadapt}'s statistical guarantee while cutting active brackets to $H_n=O_d((n+2d)^d)$ and fixed-$d$ validation time from $T^{\Theta(d^2)}$ to $O_d(n^d T)=O_d(T^{1+d/2}(\log T)^{d/2})$ since $n=O_d(\sqrt{T\log T})$.

\paragraph{Partial propensity logs.}
Suppose the logs supply bounds $l_t(f)\le\mu_t(f)\le u_t(f)$ on every history. For each $f$, project the report onto
\[
 D_f=\left[T^{-1}\sum_t l_t(f),\,T^{-1}\sum_t u_t(f)\right].
\]
The target lies in $D_f$, so this projection cannot increase the error on any record and preserves i.i.d.\ consistency. When the report itself is a projection onto an empirical interval, the two projections in this order amount to projection onto the intersection if it is nonempty. If the intervals are disjoint, use the endpoint of $D_f$ nearest the empirical interval. This convention also covers records where the empirical certificate fails.

\subsection{Numerical examples and the two-valued case}\label{app:examples}
For thresholds and intervals on an infinite countable line, the preceding calculations give $(B,e_\infty)=(1/2,3/8)$ and $(3/4,7/16)$, respectively. Theorem~\ref{ext:thm:pareto} therefore gives deterministic-path allowances of $1/8$ and $5/16$, compared with $1/2$ on root paths.
\begin{proposition}[Query-dependent ranges]\label{prop:two-valued}
Suppose each $f\in\F$ admits a two-valued proxy $h_f:X\to[0,1]$ with
$\|f-h_f\|_\infty\le\xi$, allowing constant proxies.
Write every nonconstant proxy as $h_f=a_f+\alpha_f g_f$ with $g_f$ binary and
$\alpha_f>0$. For each integer $n\ge1$ and each $1\le j\le n$, form
$\mathcal H_j=\{g_f:(j-1)/n<\alpha_f\le j/n\}$.
Assume that for each nonempty such class there are histogram reports whose
uniform losses have uniformly vanishing upper tails above
$e_\infty(\mathcal H_j)+\epsilon$ for every fixed $\epsilon>0$.
Then $e_\infty^{\mathrm{perm}}(\F)-e_\infty(\F)\le2\xi$.
Under this hypothesis, exact proxies ($\xi=0$) give equal risks.
\end{proposition}
\begin{proof}
Let $\mathcal H=\{h_f:f\in\F\}$. For a fixed bin set $l=(j-1)/n$,
$u=j/n$ and $r=e_\infty(\mathcal H_j)$.
Choosing one representative per binary query and rescaling ordered reports
gives $e_\infty(\mathcal H)\ge lr$ (trivially for $l=0$).
Rescale the histogram reports back to the proxy ranges, reporting constants
exactly. A union bound for fixed $n$ gives simultaneous loss at most
$u(r+\epsilon)\le e_\infty(\mathcal H)+1/n+\epsilon$ in each bin
with probability tending uniformly to one.
Clip the reports and take expectations, then let $\epsilon\downarrow0$
and $n\to\infty$. Thus $e_\infty^{\mathrm{perm}}(\mathcal H)=e_\infty(\mathcal H)$.
Using the reports for $h_f$ on $f$ adds at most $\xi$ to the histogram risk.
Choosing one $f$ per proxy similarly gives
$e_\infty(\mathcal H)\le e_\infty(\F)+\xi$.
\end{proof}

\section{The VC-dimension boundary for ordered adaptation}\label{app:vc-boundary}

This section proves Proposition~\ref{prop:vc1-adapt}, Theorem~\ref{thm:vc-boundary}, and Corollary~\ref{cor:twins}. Here $R_{T,k}(M)$ and $I_T(M)$ range over ordered reports $M_T(X_{1:T},f)$ (reduced to deterministic clipped reports by seed averaging), with $R_k(M)=\limsup_T R_{T,k}(M)$, $I(M)=\limsup_T I_T(M)$, and $\gamma_k=1-1/k$ ($1/\infty=0$).

\paragraph{Why finite VC dimension is necessary.} If $\VC(\F)=\infty$, shattering $mb$ points in $m$ groups of size $b\ge2$ and sampling uniformly from one preselected point per group leaves $\ge m-T$ unvisited groups on which independent posterior draws disagree with probability $1-1/b$, forcing $I_T(M)\ge\frac12(1-T/m)(1-1/b)\to1/2$ as $m,b\to\infty$.

\subsection{Finite permutation cover and pair protection}
Fix integers $T\ge1$, finite branching $k\ge2$, and population size $m>\max\{T,\sum_{j=1}^T k^j\}$ (leaving a spare color in $[m]$). Color edges of the full depth-$T$ $k$-ary tree distinctly in $[m]$; each $\pi\in S_m$ recolors it into $A_\pi$. Form a finite bipartite multigraph between $\{A_\pi:\pi\in S_m\}$ and a single population vertex $B$: for each $\pi\in S_m$ and branch $\sigma\in[k]^T$, add edge $e=(\pi,\sigma)$ labeled by the \emph{ordered} $T$-tuple of colors along $\sigma$ in $A_\pi$. Let $E$ be this multiset of edges.

With $G=S_3$, $\Omega=G^E$, and $\mathcal G=G^\Omega$ under pointwise multiplication, define coordinate shifts $\tau_e\in\mathcal G$ by $\tau_e(\omega)=\omega_e$. Lift each vertex $v$ to $(v,g)$ ($g\in\mathcal G$), joining $(A_\pi,g)$ to $(B,\tau_e g)$ for every $e=(\pi,\sigma)\in E$ (reverse traversal left-multiplies by $\tau_e^{-1}$). Place one formal point of each color $c\in[m]$ at every lifted vertex and identify color-$c$ points across lifted edges carrying $c$, taking transitive closure; write $x(v,g,c)$ for the equivalence class of $c$ at $(v,g)$~\citep[cf.][]{otto18}.

\begin{lemma}[Protection of a pair]\label{lem:vc-pair}
Suppose no edge incident to base vertex $v$ carries both colors $c_1$ and $c_2$ ($c_1\ne c_2$). If $(v',g')$ shares both $x(v',g',c_1)=x(v,g,c_1)$ and $x(v',g',c_2)=x(v,g,c_2)$ with $(v,g)$, then $v'=v$ and $g'=g$.
\end{lemma}
\begin{proof}
Walks in color $c_1$ and in color $c_2$ from $v$ to $v'$ represent $W=g'g^{-1}\in\mathcal G$ as two products of $\tau_e^{\pm1}$ on $\Omega=G^E$; independent coordinates $\omega_e$ force $W(\omega)$ to depend only on edges carrying both $c_1$ and $c_2$, hence to be independent of all edges incident to $v$. Applying the local gauge transformation $\tilde\omega_e=a_{\mathrm{end}}\omega_e a_{\mathrm{start}}^{-1}$ ($a_v=a\in S_3$, $a_u=\mathrm{id}$ for $u\ne v$) gives $a_{v'}W(\omega)a^{-1}=W(\tilde\omega)=W(\omega)$ for all $\omega$ and $a\in S_3$. If $v'\ne v$ ($a_{v'}=\mathrm{id}$) this forces $a=\mathrm{id}$, impossible; thus $v'=v$ and $W(\omega)\in Z(S_3)=\{\mathrm{id}\}$, giving $g'=g$.
\end{proof}

\subsection{Exact VC dimensions and ordered coupling}
On component $(T,k,m)$, restrict each $(A_\pi,g)$ to colors present on $A_\pi$. For each branch $\sigma\in[k]^T$ at $(A_\pi,g)$, define a query equal to $1$ on the $T(k-1)$ unselected sibling edges along $\sigma$ in $(A_\pi,g)$ and $0$ elsewhere. Any branch $\sigma'$ of $A_\pi$ meets this positive set at most once (at its first divergence from $\sigma$), so no edge incident to $A_\pi$ carries two positive colors, and Lemma~\ref{lem:vc-pair} forbids any two positive points from co-occurring in any other copy $(v',g')$ (including every $(B,g')$). Taking the countable disjoint union over all admissible $(T,k,m)$ forms $\F_{\mathrm{perm}}$; restricting to components with $k\le r$ ($2\le r<\infty$) forms $\mathcal H_r$, with $\F_2:=\mathcal H_3$.

\paragraph{Exact dimensions.} If three positives of one query occupy $\ge2$ depths in $(A_\pi,g)$, any query marking two of them including a deepest one must live on $(A_\pi,g)$ by Lemma~\ref{lem:vc-pair} and follow $\sigma$ through all earlier ancestors, marking every earlier point of the triple; hence any shattered triple lies inside one sibling group. In $\F_2$ ($k\le3$) queries mark $\le2$ siblings per node ($\VC(\F_2)=2$); in $\F_{\mathrm{perm}}$ four siblings at one node cannot realize weight $2$ ($\VC(\F_{\mathrm{perm}})\le3$), while three siblings at $k=4$ realize $111$ and pairs in $(A_\pi,g)$, $000$ outside, and singletons as follows. For a desired color $c$, take its depth-one branch $e$ to $(B,\tau_e g)$. Choose a different recoloring $\pi'$ preserving the position of $c$ by swapping two other colors. Its branch $e'$ traversing $c$ leads back to $(A_{\pi'},\tau_{e'}^{-1}\tau_e g)$, sharing this point and no other sibling in the triple by pair protection. In this new tree follow a different branch to mark $c$. Thus $\VC(\F_{\mathrm{perm}})=3$, and $k=2$ components give $\Ldim(\F_2)=\Ldim(\F_{\mathrm{perm}})=\infty$.

\paragraph{Ordered coupling and sibling-marking saturation.} On $(T,k,m)$, drawing $(\pi,g)$ uniformly and descending $A_\pi$ uniformly defines admissible laws in $\mathcal L_{T,k}$ with $m_P(f;X)=\gamma_k$ identically. With $e=(\pi,\sigma)$ and $g'=\tau_e g$, $g'$ is uniform independent of $e$, randomizing $\pi\in S_m$ makes the record at $(B,g')$ a uniform without-replacement $T$-tuple from $(B,g')$ where $p_{g'}(f)\le1/m$ by Lemma~\ref{lem:vc-pair}, and conditioning $p_{g'}^{\otimes T}$ on no collisions ($q_m=(m)_T/m^T\to1$) gives $R_{T,k}(M)+I_T(M)/q_m\ge\gamma_k-1/m$. Letting $m\to\infty$ proves the lower bounds on $\F_{\mathrm{perm}}$ and $\F_2$ (where $e_2(\F_2)\le u_2<1/2$ and $e_k(\F_2)\le1/2<2/3$ for $k\ge3$, while $e_k(\F_{\mathrm{perm}})\le u_k<\gamma_k$ and $e_\infty(\F_{\mathrm{perm}})=1/2$); projecting near-minimax ordered bases onto $[e_X-a,e_X+a]\cap[0,1]$ gives the $\F_{\mathrm{perm}}$ frontier.

\subsection{The exact obstruction at bounded branching}\label{app:copy-chain}
On $\mathcal H_r$ ($2\le r<\infty$, $\mathcal H_3=\F_2$), for every cap $k\ge2$ we now prove the matching upper bound
\begin{equation}\label{eq:copy-rate}
 \min\{\gamma_k,\gamma_r\}\le \Xi_{T,k}(\mathcal H_r)
 \le \min\{\gamma_k,\gamma_r\}
       +O\!\left((\log(2T)/T)^{1/3}\right).
\end{equation}
Branching $\min\{k,r\}$ gives the lower bound, and the bound $|f(X_t)-p_t(f)|\le 1-p_t(X_t)$ gives $\gamma_k$ after averaging; it remains to prove the $\gamma_r$ upper bound. Fix a finite exchangeable mixture in $\Xi_{T,k}$ with component kernels $p_t$. Identify tree edges of a lifted copy $C$ with their points; two edges are incompatible if neither is a prefix of the other. By Lemma~\ref{lem:vc-pair}, any incompatible pair in $C$ uniquely identifies $C$, while positives of any branch query $f_\beta$ in $C$ are pairwise incompatible, so any chain of edges contains at most one distinct positive.

\paragraph{Revealed copies and near-chains on unrevealed copies.}
Set $n=\lceil(T^2\log(2T))^{1/3}\rceil$ (assuming $n\le T/2$). Expose $X_{1:n}$ and call $C$ revealed if $X_{1:n}$ contains an incompatible pair in $C$ (at most $T^2$ copies). Within a fixed copy $C$, marking unselected siblings along $\beta$ is a fixed Boolean combination of four lexicographic leaf-cylinder cuts and a domain indicator, so applying Theorem~\ref{ext:thm:orderadapt}'s brackets conditional on $X_{1:n}$ in each component (for validation concentration) and conditional on the full histogram under the pooled exchangeable law (where at most $T^2$ copies can ever be revealed, bounding missed gap traces of size $>C'T\log(2T)/n$ by $O(T^{-2})$) bounds all revealed-copy deviations by $O(n/T)$ with probability $1-O(T^{-2})$. For unrevealed copies, form the incompatibility graph on record positions in $C$; conditioning on the full histogram ($T^2$ non-edgeless graphs), a random subset of inclusion rate $n/(2T)$ (extended to a uniform $n$-subset when its size is $\le n$, probability $\ge1/2$) misses a matching of size $M_0/2$ with probability $\le 2\exp(-M_0 n^2/(8T^2))$, so with probability $1-O(T^{-2})$ every unrevealed copy becomes a chain after deleting at most $M_0=2\lceil 32(T/n)^2\log(2T)\rceil=O(n)$ positions. Indeed the endpoints of any maximal matching cover all incompatibilities, so if more deletions were needed, a matching of the indicated size would exist.

\paragraph{Predictable copy activation and one-step path bound.}
In each component set $a_u(x)=\sum_{t\le u}p_t(x)$ and activate copy $C$ immediately after the first round $u$ with $\sum_{x,y\in C\text{ incompatible}}a_u(x)a_u(y)\ge1$ (at most $T^2$ slots by pair uniqueness). With $N_u(x)=\sum_{t\le u}\one\{X_t=x\}$ and $U=\sup_{u\le T,x}|N_u(x)-a_u(x)|$ ($\E U\le2\sqrt T$ by $\ell_2$-martingale maximal inequality), any unrevealed copy on the chain event has empirical minus predictable positive count $\le M_0+U$, while before activation predictable minus empirical count is $\le 1+U$ (since $A(A-\max_{x:f(x)=1} a_u(x))\le1$ on a nonempty positive set of total predictable mass $A$, so all but one positive have combined predictable mass at most one). For a tracked copy $C$ and kernel $p$ ($a=p(C)$), set $g(x)=a$ outside $C$ and $g(x)=\max_{\beta\text{ traversing }x}p(f_\beta)$ for $x\in C$: two distinct edges can mark each other under their chosen branches only if they are siblings, so summing over sibling groups $G$ ($|G|\le r$) gives
\[
 \sum_{x\in C}p(x)g(x)\le\tfrac12\Big(a^2+\sum_G p(G)^2-2\sum_{x\in C}p(x)^2\Big)\le(1-1/r)a^2,
\]
whence $\E_p g\le a(1-a)+\gamma_r a^2\le\gamma_r$.

\paragraph{Post-activation intervals.}
Let $J_t\subset C$ collect edges incompatible with $\ge2M_0$ earlier observations in $C$ (hit at most $M_0$ times on the chain event). For each activated slot, the mask $J_t$ counts only past draws and $g_t$ uses the current kernel. Conditional Hoeffding over activated slots and intervals $I$ gives $\sum_{t\in I}g_t(X_t)\le\gamma_r|I|+O(\sqrt{T\log(2T)})$ and $\sum_{t\in I}p_t(J_t)\le\sum_{t\in I}\one\{X_t\in J_t\}+O(\sqrt{T\log(2T)})$ outside probability $O(T^{-2})$. For any branch $\beta$, up to the $4M_0$-th post-activation draw in $C$ off $\beta$ we have $p_t(f_\beta)\le g_t(X_t)$ off those $\le4M_0$ steps; thereafter, at least $3M_0$ off-$\beta$ draws lie on the retained chain, all departing $\beta$ at one common edge $y$, so every positive of $f_\beta$ except $y$ lies in $J_t$ and contributes $\le\sum_{t\in I}p_t(J_t)+2U$. Summing bounds gives discrepancy $\le\gamma_r T+O(n+M_0+\sqrt{T\log(2T)}+U)$, proving \eqref{eq:copy-rate}, $\Xi_k(\F_2)=\min\{\gamma_k,2/3\}$, and the exact $\F_2$ frontier via Theorem~\ref{thm:criterion}.

\subsection{A sharp sibling bound and its realization}\label{app:split}
We separate a finite extremal problem from the passage to arbitrary ordered records. For $k\ge2$ finite, put $l=\lfloor k/2\rfloor$, $r=\lceil k/2\rceil$ and
\[
 D_k=\frac{l}{l+1}+\frac{r}{r+1},\qquad
 b_k^{\mathrm{split}}=1-\frac{1}{2D_k},\qquad
 \rho_k=\max\{b_k^{\mathrm{split}},\min(\gamma_k,2/3)\}.
\]
Use $b_\infty^{\mathrm{split}}=\rho_\infty=3/4$. All matrices below are binary with zero diagonal. A row is the set marked when its index is drawn. Call an array admissible if, on every triple of columns, its rows omit at least one of $110,101,011,111$. This is precisely the local restriction imposed by VC dimension two when the empty trace and all singletons are available separately.

\begin{lemma}[Extremal marking rule]\label{lem:split}
For matrices $M$ of order at most $k$ satisfying this restriction, the supremum of $p^\top M p$ over probability vectors and matrices is $\rho_k$. For $k=\infty$ take all finite orders.
\end{lemma}
\begin{proof}
For a fixed matrix maximize over the simplex, restrict to the positive support of a maximizer, and put $D=M+M^\top$, $v=p^\top M p$. Transferring mass between any two supported indices gives $(Dp)_i=2v$ there. Join $i,j$ when $D_{ij}=2$.

If three vertices form a triangle $A$, its rows supply all three two-positive traces, hence no row can mark all of $A$. Every vertex $x$ has $\sum_{i\in A}D_{xi}\le4$. This is immediate inside $A$ or with at most one mutual neighbor in $A$. Otherwise $x$ has exactly two such neighbors $i,j$. It cannot mark the third vertex $h$, and $h$ cannot mark $x$ either, since the triangle $\{i,j,x\}$ also excludes $111$. Averaging gives $6v\le4$.

Otherwise take a vertex of maximum neighborhood mass $d$, with independent neighborhood $N$. The unordered edge weight $W=\sum_{\{i,j\}\text{ joined}}p_i p_j$ is at most $d(1-d)$, since summing weighted degrees over the complement counts every edge at least once. All other unordered pairs contribute at most once. For $a=|N|$, $b=|\operatorname{supp}p|-a$ this gives
\[
 \begin{aligned}v&\le \tfrac12(1-\sum_i p_i^2)+W
 \le 1-\tfrac12\{(1+1/a)d^2+(1+1/b)(1-d)^2\}
 \\&\le 1-\frac{1}{2(a/(a+1)+b/(b+1))}.\end{aligned}
\]
Omit an empty group's term. Concavity and monotonicity of $s/(s+1)$ favor balanced sizes summing to $k$. Thus $v\le b_k^{\mathrm{split}}$.

For equality in this last bound, order two groups of sizes $l,r$. A draw marks the opposite group and all strictly later siblings in its own group. In any triple two columns lie in the same group. Marking the earlier forces marking the later, excluding a two-positive trace. Assign each member of a size-$s$ group mass $1/((s+1)D_k)$. Mutual pairs are exactly cross pairs, and each within-group pair contributes once. This gives equality throughout. Uniform off-diagonal marking on two or three points supplies the other term of $\rho_k$. Letting $k$ increase proves the unrestricted assertion.
\end{proof}

\paragraph{From the rule to a class.}
Use the finite covers of Appendix~\ref{app:vc-boundary}, with a separate component for every admissible $(T,h,m)$, where $h\ge2$ denotes branching. At every node apply the balanced two-group rule in the original child order, before recoloring. A branch query marks just these siblings at its visited nodes and vanishes elsewhere. Take the disjoint union with $\mathcal H_3$, extending queries by zero, to form $\mathcal D$. This is one countable-domain class independent of the sampler cap. Every branch meets a query's positives at most once, so pair protection still applies. In a co-positive triple spanning levels, any query marking a deepest and a second edge is confined to that copy and follows the original branch to the deepest parent. Choosing the omitted edge at an earlier level forces its inclusion. At a single level the triple consists of siblings, where Lemma~\ref{lem:split}'s missing pair cannot be supplied by another copy. Thus $\VC(\mathcal D)\le2$, with equality and infinite Littlestone dimension from $\mathcal H_3$.

\paragraph{Lower bound at every horizon.}
Use branching $h=k$ for finite $k$ and the maximizing two-group probabilities independently at each visited node, or the smaller off-diagonal component when better. Choose the copy uniformly as before. Given any abstract branch, uniform recoloring makes its ordered colors a uniform injective tuple, and $\tau_e g$ remains uniform independently. Hence the pooled record law is exchangeable even for nonuniform branch probabilities. The query indexed by the sampled branch has empirical mean zero and expected predictable mean $p^\top M p$ by conditioning at each parent. This proves $\Xi_{T,k}(\mathcal D)\ge\rho_k$ directly. Every population copy contains at most one positive, so the same collision argument gives $R_{T,k}+I_T\ge\rho_k$ on sending $m\to\infty$. For unrestricted support then let $h\to\infty$. In particular, a general near-empirical rule cannot evade the bound by looking for a nonrandom order.

\paragraph{Matching upper bound for the split components.}
Apply the argument of Appendix~\ref{app:copy-chain} with the following two changes. First, within a fixed copy the set of branches marking an edge is a union of at most two intervals in lexicographic leaf order. At its parent these are the opposite group and the strictly earlier part of its own group. Membership is a fixed Boolean combination of four endpoint cuts and an in-copy indicator, uniformly in branching. Thus revealed copies have the same prefix bound.

Second, for a tracked copy $C$ and probability kernel $p$ let $a=p(C)$. For each $x\in C$ take a branch through $x$ attaining $g(x)$ from Appendix~\ref{app:copy-chain}. Record its marks on the supported edges of $C$ as row $x$. The diagonal vanishes. Two distinct edges can mark each other only when they are siblings in opposite groups. Indeed, marking a deeper edge requires traversing its parent, which precludes the reverse mark at the earlier level. Color each edge by its group at its own parent. The mutual graph is bipartite. Applying the triangle-free calculation above to $p(\cdot\mid C)$ (which needs no stationarity), and using $g=a$ outside $C$, gives
\[
 \E_p g\le a(1-a)+b_k^{\mathrm{split}}a^2\le b_k^{\mathrm{split}},
\]
also when $a=0$, since $b_k^{\mathrm{split}}\ge1/2$. Positive edges remain incompatible, and after a common departure $y$ every marked edge except possibly $y$ is incompatible with the off-branch chain. All activation, deletion and interval bounds therefore apply unchanged. For $\mathcal H_3$ use \eqref{eq:copy-rate}. The two arguments hold simultaneously by a union bound under the same pooled law, including the common $\ell_2$ fluctuation $U$. Consequently
\[
 \rho_k\le\Xi_{T,k}(\mathcal D)\le\rho_k+O((\log(2T)/T)^{1/3}).
\]
The exact frontier follows from Theorem~\ref{thm:criterion}. The matrix upper bound is local. An arbitrary VC-two class need not supply the singleton traces or the copy structure used here.

\paragraph{An explicit score for $\mathcal D$.}
Here is a finite implementation of the preceding proof. For $k=2$ take the constant $\gamma_2$. Indeed $|f(X_t)-p_t(f)|\le 1-p_t(X_t)$ simultaneously for all queries, and its upper bound has conditional expectation at most $\gamma_k$ by Cauchy--Schwarz. For $k\ge3$ the one-step bounds in the two types of copy are both at most $\rho_k$. Use $T=b$, $n$ and $B=M_0$ as defined in Appendix~\ref{app:copy-chain} and $h=\sqrt{40T\log(2T)}$. If $n>T/2$ use score one. Otherwise inspect the following two conditions.
\begin{enumerate}[leftmargin=*]
\item In every copy revealed by the prefix, each union of up to four training gaps on the four endpoint coordinates contains at most $s=\lceil40(T/n)\log(2T)\rceil$ validation positions in the copy. Include the fixed domain indicator exactly, with no gap.
\item In every unrevealed copy a chain covers all its observations except at most $B$ positions.
\end{enumerate}
Only copies with an incompatible pair on the record require inspection. In a finite component, enumerate these copies. Use score one on failure and otherwise
\[
 S_T=\min\{1,\rho_k+(n+s+6B+3h+100\sqrt T+3)/T\}.
\]
On each orbit the failure probability is $O(T^{-2})$ by the matching proof and the trace bound $T^2(T+1)^8$ for the gap unions. Thus the orbit budget is $\rho_k+O((\log(2T)/T)^{1/3})$.

To check the adaptive side, fix any single policy. Each revealed copy has at most $2(2T+2)^8$ bracket endpoints, using training edges in the copy. Except with probability at most $1/(4T^2)$ all endpoint count errors are at most $h$, and the two interval bounds after activation hold with error $h$. Indeed a union bound costs at most $(4T^2(2T+2)^8+2T^4)\exp(-2h^2/T)$, using conditional Hoeffding. On records passing the two inspections, revealed errors are therefore at most $n+s+h$ in counts. Before activation the two directions cost at most $B+U+2$. After activation the first interval costs at most $\rho_k T+h+4B$ and the second at most $B+h+2U$ in the predictable-minus-empirical direction. The reverse direction uses the chain bound throughout. Hence only the excess of $3U$ over $100\sqrt T$ needs to be charged. Since $\E U^2\le4T$ by the same maximal inequality,
\[
 \E_P(\Delta(P,X)-S_T)\le (4T^2)^{-1}
 +\frac{\E(3U-100\sqrt T)_+}{T}
 \le (4T^2)^{-1}+\frac{36}{100\sqrt T}\le T^{-1/2}.
\]
Thus this is an explicit score with the required adaptive slack and an asymptotically sharp orbit budget. 

\begin{corollary}[Equal spectra, different adaptation costs]\label{cor:twins}
There exist two countable-domain binary classes of VC dimension two and infinite Littlestone dimension sharing $B_k=\gamma_k$, $e_k=e_k^{\mathrm{perm}}=\ell_k$ for all $k\ge2$, and identical persistent binary templates and tilted spectra in both directions, yet satisfying $\Xi_k=0$ on one and $\Xi_k=1/2$ on the other for all $k\ge2$, separating their ordered frontiers at every finite $k\ge2$.
\end{corollary}
\begin{proof}
\emph{The path family.}
Take all infinite paths on the full binary tree with countably many extra coordinates fixed at zero. Add every indicator of a subset of at most two extra points, zero on the tree. The added class is infinite. It shatters a pair but no triple, and no positive set mixes the two domains. Thus the union has VC dimension two. Use the path histogram report on path queries and the empirical report on sparse queries. The latter have simultaneous expected error at most $2/\sqrt T$ by the singleton second-moment bound in Appendix~\ref{app:local}. The same estimate gives zero hidden deviation for the sparse class. Apply Corollary~\ref{cor:union-order} and the path certificate to get $\Xi_k=0$.

\emph{The binary cover and its VC dimension.}
For the second take $\mathcal H_2$. Its VC dimension is at most two by inclusion in $\F_2$. Two siblings left unchosen at different depths of the same branch realize $11$. Continuing through the second instead gives $10$. To obtain $01$, traverse a cover edge carrying the second color to a population copy and return along an edge of a different permutation carrying that color. Keep the location of that color fixed and swap two other colors. Return using a branch through the designated edge, then mark it with a separate query branch that takes its sibling. A spare color allows a distinct permutation. Pair protection excludes the first point there. Another component gives $00$.

\emph{Recovery lower bounds.}
Each $\mathcal H_d$ contains identity trees of arbitrary arity and depth. Inside a sufficiently deep binary copy, select $m$ incomparable descendants of the current prefix. At each descendant present one outgoing edge as a column. To realize column $i$ alone, extend the branch to descendant $i$ and take its other edge, then recurse below it. This proves the lower bounds $B_k\ge\gamma_k$ and $e_k\ge\ell_k$ by Appendix~\ref{app:reference}, and gives infinite Littlestone dimension. The same antichain construction, now following the presented edge, works on ordinary binary root paths. The reverse deviation bound is universal. In particular $e_\infty=1/2$ on all these classes.

\emph{A common histogram report.}
For the matching histogram upper bound on $\mathcal H_2$ take $3\le k<\infty$. Track copies as above, now also activating a copy as soon as an incompatible pair in it is observed. There are at most $2T^2$ slots. Under any adaptive law, before activation all observations in that copy form a chain, and the same singleton argument bounds the absolute discrepancy of every query there by $U+1$, plus one for the activation step. On a prefix of length $s$ this bounds the signed tilted sum $\sum_{t\le s}(b_k f(X_t)-p_t(f))$ from above by $U+2$ for both $f$ and $1-f$, where $b_k\le1$ is the slope. After activation the copy is fixed. Interchanging the two sibling edges at every node as a relabeling of the domain makes the queries ordinary path indicators with extra fixed zeros. Apply Lemma~\ref{lem:frozen} and conditional Hoeffding to both pointwise envelopes in each slot. Uniformly over slots the subsequent tilted sums are at most $(T-s)g_\pm+O(\sqrt{T\log(2T)})$ outside probability $O(T^{-2})$. Since $g_\pm\ge0$, the single histogram report $\ell_k-g_++b_k e_X$ has limiting risk at most $\ell_k$. Tracking serves only the proof. At cap two the universal upper bound is $\ell_2$, and at infinity the constant report suffices. Finally \eqref{eq:copy-rate} gives $\Xi_k=1/2$ on $\mathcal H_2$, so Theorem~\ref{thm:criterion} proves the separation.

\emph{Equality of the persistent templates.}
Here a binary template is any fixed finite matrix prescribing one trace row per child on the distinct columns of a node. It is persistent when that test is realizable to arbitrary depth, allowing the columns to vary by node. If its rows are identical, both classes realize the trace on sufficiently many positive and negative points and repeat it. Otherwise fix a nonconstant column. In the first class choose a child with label one in this column at each of three successive nodes. The three tested points are distinct. A point selected earlier has fixed label one for every remaining witness, whereas the next test must admit both labels. No added query can survive three distinct positive requirements. Starting with depth $D+3$ thus leaves depth $D$ witnessed entirely by paths with fixed extra zeros.

In $\mathcal H_2$ take a row with one in the nonconstant column twice in succession. Those two points are distinct, since the first now has fixed label and the second still admits both labels. They are positive for a common query, so by pair protection all remaining witnesses belong to a single tree copy. Interchange siblings there. The remaining tree is a path test on a finite binary tree with zero coordinates outside it, hence is realized in the first class by extending paths and mapping outside points to extra zeros. Conversely any finite test on binary paths with extra zeros transfers to a sufficiently deep binary copy by the inverse sibling relabeling, using points from other components for fixed zeros. This proves equality for every matrix, including the complemented matrices.

\emph{Why all tilted scores agree.}
Let $\mathcal P_0$ consist of the binary paths with the extra zero coordinates, before adding sparse queries.
Fix $b\in[0,1]$ and a cap $k$, possibly infinite.
Work throughout with either the indicated classes or their complements, and let $G$ be the corresponding $G_{b,k}$ of $\mathcal P_0$ from Appendix~\ref{app:background}.
Then $G\ge0$ since one can repeat a point at which some query in the chosen direction vanishes.
For a sparse query or its complement the tilted sum is at most the absolute centered sum, bounded simultaneously by $2U$ in the notation of the copy-activation argument.
Since $\E U\le2\sqrt T$, the block upper tails for $\mathcal P_0$ show that adjoining the sparse queries preserves $G$.

For $\mathcal H_2$, the pre-activation bound $U+2$ above holds for every $b\le1$, also for copies never activated.
After activation, sibling interchange embeds the entire copy in $\mathcal P_0$, mapping all outside points injectively to extra zero coordinates before complementation.
Conditional on the activation history, this fixed injection transports the remaining policy without changing its cap or losing any history.
For each $\epsilon>0$, the fixed-block proof in Appendix~\ref{app:background} bounds the probability that a suffix of length $s\ge\epsilon T$ in this slot has tilted supremum above $s(G+\epsilon)$ by $\exp(-c_\epsilon s)$ for all sufficiently large $T$, uniformly in the history.
A union bound over at most $2T^2$ slots suffices.
Shorter suffixes contribute at most $\epsilon T$.
Taking expectations, dividing by $T$ and sending $T\to\infty$ and then $\epsilon\downarrow0$ gives the upper bound $G$.

Conversely, fix $T$.
A policy with finitely supported kernels has only finitely many reachable histories.
All tree edges in its menus fit inside one sufficiently deep binary copy, with extra zero coordinates sent to points of other components.
After sibling interchange, every path trace on these menus is realized, also after complementation.
Thus the transported policy attains at least the original expected tilted supremum.
For infinite supports, approximate each kernel at each history within $\delta$ in total variation by restricting to a finite set and renormalizing.
Coupling until the first mismatch gives failure probability at most $T\delta$.
On matched records the normalized tilted suprema differ by at most $\delta$, since all conditional means do.
They lie in $[-1,1]$, so the error in expectation is at most $(2T+1)\delta$.
Letting $\delta\downarrow0$ at fixed $T$ and then taking the horizon limit proves the reverse bound.

\end{proof}

\subsection{Universal ordered adaptation at VC dimension at most one}
\begin{proof}\emph{of Proposition~\ref{prop:vc1-adapt}.}
For $\varnothing\ne\F\subseteq\{0,1\}^X$ on countable $X$ with $\VC(\F)\le1$ ($|\F|=1$ is immediate), fix $f_0\in\F$; then $A_x=\{f\in\F:f(x)\ne f_0(x)\}$ is laminar (overlapping $A_x,A_y$ without containment shatters $\{x,y\}$). On each finite set of queries take the distinct nonempty traces, add singletons and the full set, and order the resulting inclusion tree by a depth-first traversal. Its leaf order makes every trace an interval; Tychonoff compactness of $\{0,1\}^{\F\times\F}$ extends these closed finite-coordinate constraints to a total order $\le$ on arbitrary $\F$ with $A_x=U_x\setminus L_x$ convex ($L_x=\{g\in\F:g<h\ \forall h\in A_x\}$, $U_x=L_x\cup A_x$), embedding $\F$ into $d=3$ fixed ordered coordinates ($U_x,L_x,f_0(x)$) and $J=1$ Boolean map. Theorem~\ref{ext:thm:orderadapt}'s prefix switch ($\Lambda_T=O(\log T)$) with a near-minimax ordered base $B_T$ for $\F$ yields the stated bounds.
\end{proof}

\section{Exchangeable records and the ordered frontier}\label{app:exchange}
We prove Theorem~\ref{thm:criterion}. The rounding proof in Appendix~\ref{app:grid} identifies the grid supremum with the supremum over all finite mixtures on finite alphabets having exchangeable pooled records. Fix cap $k$, abbreviate $V_q=\Xi_{q,k}$ for block length $q\ge1$, and let $J_q$ be the analogous supremum requiring the pooled record law to be a finite mixture of product laws $p^{\otimes q}$ (finitely supported $p$ of unrestricted support size, while adaptive components $P_i$ stay in $\mathcal L_{q,k}$). Conditioning at block splits makes $qJ_q$ and $qV_q$ subadditive. For a feasible length-$N$ pool, let $Q$ be its marginal on $q\le N$ distinct positions. Sampling with replacement from the random full histogram gives the product mixture $H=\alpha Q+(1-\alpha)Q'$ with $\alpha=\prod_{j=0}^{q-1}(1-j/N)$. Every contiguous $q$-block has marginal $Q$. Its adaptive decomposition conditions each original component on its past, preserving its kernels there. Scale these weights by $\alpha$ and fill the remaining $Q'$ with deterministic records. The block's mean discrepancy is therefore at most $J_q/\alpha$. The triangle inequality over complete blocks and a remainder gives $V_N\le J_q/\alpha+q/N$, so sending $N\to\infty$ and taking $\inf_q$ proves
\begin{equation}\label{eq:two-limits}
 0\le J_q\le V_q,\qquad
 \lim_{q\to\infty}J_q=\inf_{q\ge1} J_q=\inf_{q\ge1} V_q=\lim_{q\to\infty}V_q=\Xi_k\le B_k.
\end{equation}
Moreover, with $v=\VC(\F)<\infty$ and $\eta_q=\sup_p\E_{p^{\otimes q}}\|e_X-p\|_\infty\le C\sqrt{(v+1)/q}$, coupling adaptive and product components on their common record gives
\begin{equation}\label{eq:exchange-necessity}
 J_q\le R_{q,k}(M)+I_q(M)+\eta_q,
\end{equation}
forcing $R_k(M)+I(M)\ge\Xi_k$ alongside $R_k(M)\ge e_k$.

\subsection{A finite alphabet and a certified score}\label{app:grid}
On a fixed alphabet the primal over grid policies is the dual of the score program above: put weights $v_O$ totaling one on orbits, require $\sum_P u_P P(x)\le v_{O(x)}/|O(x)|$ and $u_P\ge0$. Fill every slack with a point mass at that word. Its target equals its empirical mean, so it contributes zero and gives the stated exchangeable primal. All sets are finite.

Let $u=\min(k,|A|)$. For each history independently round the vector $Hp$ of transition counts to integers. Keep integer parts and round the fractions by repeatedly picking two fractional entries and moving along $(1,-1)$ to a random endpoint of the feasible segment in $[0,1]^2$. Choose probabilities giving mean displacement zero. The sum is integral, so the procedure terminates without a lone fractional entry. With $p'$ the resulting kernel, its support is contained in the original support, $\E p'=p$, and $\operatorname{Var}(p'_i)\le1/(4H^2)$. For $i\ne j$ the product of the two coordinates is a supermartingale: the conditional change in expectation is minus the variance of the displacement when the pair moves together, and zero otherwise. Hence for $C=\operatorname{Cov}(p')$, off-diagonal entries are nonpositive and row sums vanish. In particular,
\[
 \tfrac12\sum_{i,j}|C_{ij}|=\operatorname{tr}C\le u/(4H^2).
\]
This sign information replaces a sum of $u^2$ separate covariance bounds by a sum of $u$ variances.

Sample the entire rounded policy before generating a record. Independence across histories preserves every word probability in expectation. Given a full word with next letter $i$ at this history, only the likelihood factor $p'_i/p_i$ reweights the local rounding law. Thus the conditional mean of $p'_j$ changes from $p_j$ by $C_{ij}/p_i$ for $p_i>0$. Averaged over next letters the total variation change of this posterior mean is $\tfrac12\sum_{i,j}|C_{ij}|$. Averaging over histories and times, the expected sup-norm distance between the original target and the posterior mean target is at most $\delta=u/(4H^2)$. The triangle inequality and conditional Jensen give $d_P\le\E_{P'}d_{P'}+\delta$. Pooling preserves exchangeability, so $v_H\le V(A,q,k)\le v_H+\delta$ and the grid score plus $\delta$ dominates every real policy in expectation. Truncating at one as in Lemma~\ref{lem:orbit} costs at most $q^{-1/2}$ in adaptive slack. Taking the supremum over finite alphabets and grid sizes proves the asserted representation of $\Xi_{q,k}$.

\paragraph{A two-letter check.}
For a single query $f(x)=x$ on $\{0,1\}$ at $q=2,k\ge2$, let $r$ be the magnitude of the first centered increment. The best expected absolute sum conditional on that increment is $(1+r^2)/2$: for positive sign maximize $(1-p)(r+p)+p(1+r-p)$ on $p\ge r$ at $p=(1+r)/2$, while $p<r$ gives $r$. Reflect for negative sign. Since $\E r^2\le1/4$, division by two gives $5/16$. A fair first letter and second-letter probabilities $3/4$ after one and $1/4$ after zero attain it with an exchangeable law. Hence the grid with $4\mid H$ is already exact here.

\subsection{Dual orbit scores and single-decision attainment}
\begin{lemma}\label{lem:orbit}
For every $q\ge1$ there exists a score $S_q:X^q\to[0,1]$ such that $\sup_O\langle S_q\rangle_O\le V_q$ and $\sup_{P\in\mathcal L_{q,k}}\E_P[\Delta(P,X)-S_q(X)]\le q^{-1/2}$.
\end{lemma}
\begin{proof}
On any finite permutation-closed union of finite-support laws (including deterministic records), minimizing $t$ over $\tilde S\ge0$ subject to orbit averages $\le t$ and $\E_P\tilde S\ge\E_P\Delta(P,X)$ dualizes to maximizing $\sum_i u_i\E_{P_i}\Delta(P_i,X)$ under $\sum_i u_i P_i(x)\le v_{O(x)}/|O(x)|$ ($\sum_O v_O=1$); filling orbit slack with deterministic records bounds the LP value by $V_q$ and $\tilde S(x)\le|O(x)|V_q\le q!$, so product compactness yields a global $\tilde S:X^q\to[0,q!]$ for all finitely supported $P\in\mathcal L_{q,k}$. Conditioning any $P\in\mathcal L_{q,k}$ on an event $A$ ($p_A=\Prb_P(A)>0$, $Q=P(\cdot\mid A)\in\mathcal L_{q,k}$) gives $\E_Q\|m_P-m_Q\|_\infty\le q^{-1}\sum_{t=1}^q\E_Q\TV(P_t,Q_t)\le\sqrt{\log(1/p_A)/(2q)}$ by KL chain rule and Pinsker's inequality, extending $\E_P\tilde S\ge\E_P\Delta(P,X)$ to all $P\in\mathcal L_{q,k}$ via increasing finite record sets ($p_A\to1$). Setting $S_q=\min(\tilde S,1)$ preserves $\E_{p^{\otimes q}}S_q\le V_q$ (since $p^{\otimes q}$ is uniform on orbits), while on $A=\{\tilde S\le1\}$ transferring $Q$ back to $P$ costs at most $p_A\sqrt{\log(1/p_A)/(2q)}\le q^{-1/2}$.
\end{proof}

Partition $X_{1:T}$ ($T\ge2$) into $m=\lfloor T/q\rfloor$ blocks of length $q=\lfloor\sqrt T\rfloor$, averaging $S_q$ and a $(1/q)$-optimal clipped ordered block base into $\bar S$ and $\bar B$; with $z=\sqrt{2\log(2T^2)/m}$, project $\bar B$ onto $[e_X-a,e_X+a]\cap[0,1]$ if $\bar S\le V_q+z$ and output $\bar B$ otherwise. Under any exchangeable law, condition on the histograms of all blocks and the remainder. Orders within the blocks are then independent and uniform, so $\Prb(\bar S>V_q+z)\le T^{-2}$ by the orbit bound, in particular under every product law; under $P\in\mathcal L_{T,k}$, conditional Hoeffding bounds $\|e_X-m_P\|_\infty\le\bar S+q^{-1/2}+z+q/T$ and $\|\bar B-m_P\|_\infty\le\mathcal E_{q,k}+1/q+z+q/T$ outside probability $T^{-2}$, so \eqref{eq:projection} yields $I_T(M)\le a+\eta_T+T^{-2}$ and $R_{T,k}(M)\le\max\{\mathcal E_{q,k},V_q-a\}+O((\log T)^{1/2}T^{-1/4})$, proving Theorem~\ref{thm:criterion}. This remainder is relative to block values, whose convergence to $e_k,\Xi_k$ need not have this rate.

\begin{corollary}[Finite unions]\label{cor:union-order}
For finitely many finite-VC binary classes $\F_1,\ldots,\F_J$ on $X$, $\Xi_k(\bigcup_{j=1}^J\F_j)=\max_{j\le J}\Xi_k(\F_j)$; in particular, ordered adaptation at rate $O(T^{-1/2})$ is closed under finite unions.
\end{corollary}
\begin{proof}
In any product-matched length-$T$ experiment, applying the block-score bound to each $\F_j$ separately and union-bounding the $O(JT^{-2})$ failure events under the matched product mixture gives $J_T(\bigcup_j\F_j)\le\max_j V_q(\F_j)+q^{-1/2}+2z+q/T+2JT^{-2}$; take $q=\lfloor\sqrt T\rfloor$ and apply \eqref{eq:two-limits} and Theorem~\ref{thm:criterion}.
\end{proof}

\subsection{One report for all sublinear entropy budgets}\label{app:entropy}
Write $Q^\circ$ for the uniform symmetrization of a law $Q$ on $X^T$. Given the histogram it is uniform on the corresponding orbit. Thus $\operatorname{KL}(Q\Vert Q^\circ)$ is the expected relative entropy of the conditional ordering law from uniform. All logarithms are natural. We prove Corollary~\ref{cor:orbit} by allowing the projection radius to depend on the log.

\paragraph{A simultaneous upper bound on empirical error.}
Let ${b_0}=\lfloor\sqrt T\rfloor$. For every $1\le b\le {b_0}$ use $m_b=\lfloor T/b\rfloor$ consecutive complete blocks, their average score $\bar S_b$, and
\[
 z_b=\sqrt{2\log(2T^2)/m_b},\qquad
 H_b=\bar S_b+b^{-1/2}+z_b+b/T,\qquad H=\min_{1\le b\le {b_0}} H_b.
\]
For each adaptive law the block proof gives $\Delta(P,X)\le H$ except with probability at most ${b_0}/T^2$ by a union bound. The partitions need not be independent. Use the base average $\bar B$ at length ${b_0}$. Set
\[
 r_T=\max\{0,V_{b_0}+{b_0}^{-1/2}+2z_{b_0}+{b_0}/T-a\},\qquad
 d(X)=\max\{a,H-r_T\}.
\]
Project $\bar B(f)$ onto $[e_X(f)-d(X),e_X(f)+d(X)]\cap[0,1]$. On the simultaneous good event, the projection inequality bounds loss by the larger of the base loss and $r_T$. Consequently
\[
 R_{T,k}(M)\le\max\{\mathcal E_{{b_0},k}+1/{b_0}+z_{b_0}+{b_0}/T,r_T\}+({b_0}+1)/T^2.
\]
The right side tends to $\max\{e_k,\Xi_k-a\}$. On any orbit, $\bar S_{b_0}\le V_{b_0}+z_{b_0}$ except with probability at most $T^{-2}$, and this inequality forces $d(X)=a$.

\paragraph{Why smaller blocks matter.}
Fix $t>0$ and choose a \emph{fixed} $b$ with $V_b+b^{-1/2}<\Xi_k+t/4$. This is possible by convergence. For all sufficiently large $T$, $b\le {b_0}$ and $z_b+b/T<t/4$. Since $a+r_T\ge\Xi_k$, the event $A_t=\{\|M_T-e_X\|_\infty>a+t\}$ implies $H_b>\Xi_k+t$ and hence $\bar S_b>V_b+t/2$. The conditional orbit calculation gives
\[
 Q^\circ(A_t)\le\exp(-m_bt^2/2)\le\exp(-Tt^2/(4b)).
\]
Taking the minimum over block lengths lets the proof choose this fixed $b$ after $t$ is specified. The estimator needs neither $t$ nor an entropy budget. Grouping relative entropy by $A_t$ and using the binary entropy bound $\log 2$ yields
\[
 \E_Q\|M_T-e_X\|_\infty
 \le a+t+Q(A_t)
 \le a+t+\frac{4b}{Tt^2}\big(\operatorname{KL}(Q\Vert Q^\circ)+\log 2\big).
\]
If $Q^\circ(A_t)=0$ then $Q(A_t)=0$ as well. Take the supremum over the prescribed budget, then the limsup in $T$, then let $t\downarrow0$. Conversely every budget includes every uniform orbit law, so the uniform-orbit lower bound in Corollary~\ref{cor:orbit} supplies the lower bound. This controls agreement with the empirical mean. To compare with a population mean under i.i.d.\ sampling one must still control $\eta_T$.

\subsection{When a few points identify a local class}\label{app:local}
A copy is a set $C_j\subseteq X$ together with a class $\F_j$ of binary functions on $X$ vanishing outside $C_j$. We always compute local games on the \emph{same} alphabet $X$, so a policy can also draw outside the copy. Identical domains at different indices count separately. Assume every $r$ distinct points belong together to at most $M$ copies for fixed positive integers $r,M$. Copies with fewer than $r$ points never need to be enumerated.

\begin{proof}\emph{of Theorem~\ref{thm:local}.}
Put $v_b=\sup_j\Xi_{b,k}(\F_j)$. Each $b\Xi_{b,k}(\F_j)$ is subadditive, so $bv_b$ is subadditive as well. Hence $v_b$ converges to its infimum. Monotonicity at each horizon gives $\Xi_k(\bigcup_j\F_j)\ge\lim_b v_b$. It would not be valid to interchange the supremum over copies and the limit.

\paragraph{Two elementary uniform bounds.}
Write $\mathcal C$ for the class of domain indicators. Its Littlestone dimension is at most $h=r+\lfloor\log_2 M\rfloor$. On any shattered binary tree, follow the positive child for $r$ levels. The points are distinct since a repeated test cannot branch both ways. At most $M$ domains remain and $s$ further levels require $2^s$ distinct domains.

For completeness, on any length-$T$ adaptive record,
\[
 \E\sup_{C}\left|e_X(C)-m_P(C)\right|
 \le \sqrt{2\log(2\sum_{j=0}^{\min(h,2T)}\binom{2T}j)/T}.
\]
Draw independent ghost observations from the successive kernels given the realized past, and use conditional Jensen to replace the means by ghost values. The joint experiment can be generated by first growing a binary tree of independent pairs from the kernel at the past selected on each branch, then choosing fair signs to order the pairs along a path. Only the first coordinate feeds the next kernel. Fix the pair tree. A rule predicting the label with higher remaining Littlestone dimension (empty class has dimension $-1$) makes at most $h$ mistakes on any realizable sequence. Each wrong choice strictly reduces the dimension because two branches of full dimension would increase it. Enumerate all schedules of at most $h$ corrections on the $2T$ tests, always scanning each pair in its original order before its sign is seen. Feed each corrected label back to the rule, using an arbitrary default in an empty class. On every path each domain is matched by a schedule. For each schedule the sum of signed label differences has moment generating function at most $\exp(T\lambda^2/2)$ by successive conditioning. Maximizing over schedules and both signs gives the display. Also
$\E\sup_x|e_X(\{x\})-m_P(\{x\})|\le T^{-1/2}$ by the second moment of the vector of singleton errors in $\ell_2(X)$.

\paragraph{Unidentified domains.}
Take a feasible exchangeable mixture at length $T$ and expose a prefix of $n=\lfloor\sqrt T\rfloor$ observations. Call $j$ identified if the prefix contains $r$ distinct points of $C_j$. For every other $j$ let $A_j$ be its at most $r-1$ distinct prefix points. Conditional on the full pooled histogram, the prefix is a uniform subset of labeled positions. The traces of all $C_j$ on this record number at most
\[
 N_T=\sum_{s<r}\binom Ts+M\binom Tr .
\]
Indeed small traces use fewer than $r$ distinct items, and larger ones are indexed by an $r$-tuple and one of at most $M$ copies. Repetitions do not change the count. Removing up to $r-1$ points multiplies it by at most $\sum_{s<r}\binom Ts$. A trace of $s$ positions is missed with probability at most $\exp(-ns/T)$. Thus except with pooled probability $T^{-2}$, all unidentified domains have $e_X(C_j\setminus A_j)=O_{r,M}(\log(2T)/n)$. For any $f\in\F_j$ the absolute error is at most
\[
 2e_X(C_j\setminus A_j)+\sup_C|e_X(C)-m_P(C)|
 +2(r-1)\sup_x|e_X(\{x\})-m_P(\{x\})|.
\]
This follows by bounding both masses off $A_j$ by the corresponding domain masses there, then subtracting the singletons of $A_j$. The last two terms are controlled in each component before averaging. Thus unidentified classes contribute $o(1)$ in expected maximum error.

\paragraph{Identified domains.}
The prefix names at most $M\binom nr$ indices. Hold $b$ fixed and take $m=\lfloor(T-n)/b\rfloor$ complete validation blocks. For those indices average the local scores of Lemma~\ref{lem:orbit}. Conditional on the prefix and the validation block histograms under the pooled law, the block orders are independent and uniform. Hence all these averages are at most $v_b+z$ except with probability at most $T^{-2}$, with
\[
 z=\sqrt{2\log(2T^2(1+MT^r))/m}.
\]
Separately, conditional on the prefix in each adaptive component, the list is fixed. Conditional Hoeffding and the score guarantee show that all the corresponding averages of block discrepancies are at most their score averages plus $b^{-1/2}+z$, with the same failure bound. A union bound after averaging the component failures gives a bound on the maximum full-record discrepancy in identified copies of $v_b+b^{-1/2}+2z+(n+b)/T$ off these events. Taking $T\to\infty$ and then $b\to\infty$ proves the upper bound.

If the local VC dimensions are uniformly bounded, the same trace count with a local Sauer bound for each identified copy proves finite VC dimension of the union. This justifies applying Theorem~\ref{thm:criterion} in the examples.
\end{proof}

\paragraph{A geometric family and a necessary uniformity.}
Take all initial segments of lines in the disjoint union of finite projective planes of unbounded prime orders, with a fixed order on each line. Extend by zero. Two points determine one line within a plane, giving $r=2,M=1$. A shattered triple must lie on one line, but its two outer points cannot be selected without the middle. Two points are shattered using the full line, other lines and another component. Binary search on long lines gives infinite Littlestone dimension. Full lines preclude uniform finite brackets (Appendix~\ref{ext:sec:adapt}), yet the ordered-cut bounds apply uniformly on individual lines, giving $\Xi_k=0$.

Conversely, partition $\mathcal D$ by its disjoint finite components, so $r=M=1$. Each has $\Xi_k=0$ by finiteness, but Theorem~\ref{thm:split} gives $\rho_k>0$ for the union at $k\ge2$. The local horizon must be common to all components.

\section{Measurability and verification map}\label{ext:sec:borel}
\paragraph{Measurability of the chronology witness.} Countability of $X^T$ makes deterministic reports and their loss suprema automatically measurable; on $\G_*$, eventually constant side words form a countable pointwise-dense subfamily per discrete $\nu$ on which $\tau_\nu$ and the intercept are fixed, so the displayed deterministic construction can also be evaluated on that countable subfamily by bounded convergence.

\paragraph{Verification map.}\label{app:verify}
The finite solver \texttt{orbit\_game.py} uses linear programming for candidates and rational flow repair and backward induction for certification. For $q=2$, the two-letter check at $H=4$ returns $v_H=5/16$. For the three singleton queries at $k=3,H=6$ it returns $v_H=4/9$ and hence $V\in[4/9,67/144]$. For this block the corrected scores of $(0,1)$ and $(1,0)$ are $79/144$ and $55/144$. Their average gives the upper endpoint $67/144$. Averaging over relabelings would equalize the scores. The path coupling in Section~\ref{sec:iid-frontier} shows when order is indispensable. The accompanying standard-library script \texttt{check\_split.py} checks the two-group values by exact arithmetic, tests all co-positive triples for selected finite trees with all external singletons allowed, enumerates the $4096$ zero-diagonal arrays of order four, and checks the rounding covariance on small grids. Only the proofs above address arbitrary sizes.

\begin{thebibliography}{99}
\bibitem[Alon et al.(2021)]{abdmny} N. Alon, O. Ben-Eliezer, Y. Dagan, S. Moran, M. Naor, and E. Yogev. Adversarial laws of large numbers and optimal regret in online classification. STOC, pp. 447--455, 2021. \href{https://doi.org/10.1145/3406325.3451041}{\nolinkurl{10.1145/3406325.3451041}}.
\bibitem[Block et al.(2022)]{smooth2} A. Block, Y. Dagan, N. Golowich, and A. Rakhlin. Smoothed online learning is as easy as statistical learning. COLT, PMLR 178:1716--1786, 2022. \url{https://proceedings.mlr.press/v178/block22a.html}.
\bibitem[Braverman et al.(2021)]{braverman21} M. Braverman, G. Kol, S. Moran, and R. R. Saxena. Near optimal distributed learning of halfspaces with two parties. COLT, PMLR 134:724--758, 2021. \url{https://proceedings.mlr.press/v134/braverman21a.html}.
\bibitem[Bubeck and Slivkins(2012)]{bubeckslivkins} S. Bubeck and A. Slivkins. The best of both worlds: Stochastic and adversarial bandits. COLT, PMLR 23:42.1--42.23, 2012. \url{https://proceedings.mlr.press/v23/bubeck12b.html}.
\bibitem[Dawid(1984)]{dawid} A. P. Dawid. Statistical theory: The prequential approach. JRSS A, 147(2), 1984. \href{https://doi.org/10.2307/2981683}{\nolinkurl{10.2307/2981683}}.
\bibitem[Diaconis and Freedman(1980)]{df80} P. Diaconis and D. Freedman. Finite exchangeable sequences. \emph{Annals of Probability}, 8(4):745--764, 1980. \href{https://doi.org/10.1214/aop/1176994663}{\nolinkurl{10.1214/aop/1176994663}}.
\bibitem[Dutta et al.(2022)]{dutta22} K. Dutta, A. Ghosh, and S. Moran. Uniform brackets, containers, and combinatorial Macbeath regions. ITCS, LIPIcs 215:59:1--59:10, 2022. \href{https://doi.org/10.4230/LIPIcs.ITCS.2022.59}{\nolinkurl{10.4230/LIPIcs.ITCS.2022.59}}.
\bibitem[Dwork et al.(2015)]{dfhprr} C. Dwork, V. Feldman, M. Hardt, T. Pitassi, O. Reingold, and A. Roth. Preserving statistical validity in adaptive data analysis. STOC, 2015. \href{https://arxiv.org/abs/1411.2664}{arXiv:1411.2664}.
\bibitem[Hadad et al.(2021)]{hadad21} V. Hadad, D. A. Hirshberg, R. Zhan, S. Wager, and S. Athey. Confidence intervals for policy evaluation in adaptive experiments. \emph{PNAS}, 118(15):e2014602118, 2021. \href{https://doi.org/10.1073/pnas.2014602118}{\nolinkurl{10.1073/pnas.2014602118}}.
\bibitem[Haghtalab et al.(2024)]{smooth1} N. Haghtalab, T. Roughgarden, and A. Shetty. Smoothed analysis with adaptive adversaries. JACM, 71(3), 2024. \href{https://doi.org/10.1145/3656638}{\nolinkurl{10.1145/3656638}}.
\bibitem[Howard et al.(2021)]{howard21} S. R. Howard, A. Ramdas, J. McAuliffe, and S. Sekhon. Time-uniform, nonparametric, nonasymptotic confidence sequences. \emph{Annals of Statistics}, 49(2):1055--1080, 2021. \href{https://doi.org/10.1214/20-AOS1991}{\nolinkurl{10.1214/20-AOS1991}}.
\bibitem[Matou\v{s}ek(2002)]{matousek02} J. Matou\v{s}ek. \emph{Lectures on Discrete Geometry}. Graduate Texts in Mathematics, vol.~212, Springer, 2002. \href{https://doi.org/10.1007/978-1-4613-0039-7}{\nolinkurl{10.1007/978-1-4613-0039-7}}.
\bibitem[Otto(2018)]{otto18} M. Otto. Acyclicity in finite groups and groupoids. 2018. \href{https://arxiv.org/abs/1806.08664}{arXiv:1806.08664}.
\bibitem[Rakhlin et al.(2015)Rakhlin, Sridharan, and Tewari]{rst} A. Rakhlin, K. Sridharan, and A. Tewari. Sequential complexities and uniform martingale laws of large numbers. \emph{Probability Theory and Related Fields}, 161:111--153, 2015. \href{https://doi.org/10.1007/s00440-013-0545-5}{\nolinkurl{10.1007/s00440-013-0545-5}}.
\bibitem[Ramdas et al.(2022)]{ramdas22} A. Ramdas, J. Ruf, M. Larsson, and W. M. Koolen. Testing exchangeability: Fork-convexity, supermartingales and e-processes. \emph{International Journal of Approximate Reasoning}, 141:83--109, 2022. \href{https://doi.org/10.1016/j.ijar.2021.06.017}{\nolinkurl{10.1016/j.ijar.2021.06.017}}.
\bibitem[Raman et al.(2025)]{raman} V. Raman, U. Subedi, and A. Tewari. A unified theory of supervised online learnability. ALT, PMLR 272:985--1007, 2025. \url{https://proceedings.mlr.press/v272/raman25a.html}.
\bibitem[Saito et al.(2021)]{saito21} Y. Saito, S. Aihara, M. Matsutani, and Y. Narita. Open Bandit Dataset and Pipeline: Towards realistic and reproducible off-policy evaluation. \emph{NeurIPS Datasets and Benchmarks}, 2021. \url{https://arxiv.org/abs/2008.07146}.
\bibitem[Vovk et al.(2003)]{vng03} V. Vovk, I. Nouretdinov, and A. Gammerman. \href{https://pure.royalholloway.ac.uk/en/publications/testing-exchangeability-on-line-2/}{Testing exchangeability on-line}. On-line Compression Modelling Project, Working Paper 5, 2003.
\bibitem[Zhang et al.(2021)]{zhang21} K. W. Zhang, L. Janson, and S. A. Murphy. Statistical inference with M-estimators on adaptively collected data. NeurIPS, 34:7460--7471, 2021. \href{https://arxiv.org/abs/2104.14074}{arXiv:2104.14074}.
\end{thebibliography}
\end{document}